\documentclass[10pt,twocolumn,letterpaper]{article}

\usepackage[pagenumbers]{cvpr} %

\definecolor{cvprblue}{rgb}{0.21,0.49,0.74}
\usepackage[pagebackref,breaklinks,colorlinks,allcolors=cvprblue]{hyperref}

\usepackage{bbding}
\usepackage{multirow}
\usepackage{colortbl}
\usepackage{lipsum}
\usepackage{mdframed}
\usepackage{soul}
\usepackage{tikz}
\usepackage[normalem]{ulem}
\usepackage[percent]{overpic}
\usepackage{graphicx}
\usepackage{subcaption}
\usepackage{pifont}

\newsavebox{\imA}\newsavebox{\imB}\newsavebox{\imC}
\newlength{\rowtot}\newlength{\rowh}\newlength{\gapw}
\def\confName{CVPR}
\def\confYear{****}

\newcommand{\method}{JUMEAU\xspace}
\title{
\method: Joint Diffusion for Map-Ego Alignment in Urban Scene Generation
}

\author{Thang-Anh-Quan Nguyen$^{1,2}$\quad
Fusang Wang$^{1,4}$\quad
Nathan Piasco$^{1}$\quad
Luis Rold{\~a}o$^{1}$\quad
Moussab Bennehar$^{1}$\\
Dzmitry Tsishkou$^{1}$\quad
Laurent Caraffa$^{3}$\quad
Fabien Moutarde$^{4}$\quad
Jean-Philippe Tarel$^{2}$\quad
Roland Br{\'e}mond$^{2}$\\
$^{1}$Noah's Ark, Huawei Paris Research Center, France\\
$^{2}$COSYS, Gustave Eiffel University, France\\
$^{3}$LASTIG, IGN-ENSG, Gustave Eiffel University, France\\
$^{4}$Center for Robotics, Mines Paris - PSL, France\\
{}
}
{}

\begin{document}
\twocolumn[{%
\renewcommand\twocolumn[1][]{#1}%
\maketitle
\begin{center}
    \vspace{-0.5cm}
    \centering
    \captionsetup{type=figure}
    \captionsetup{type=figure}
    \begin{overpic}[width=0.9\textwidth]{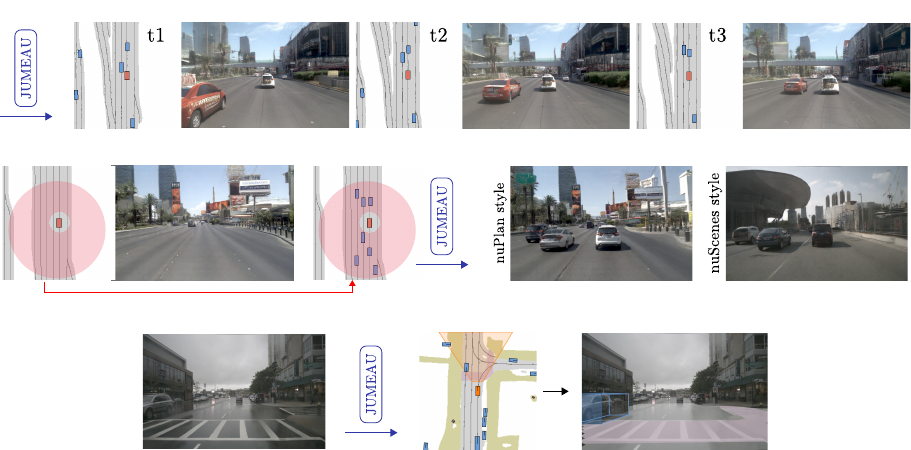}
        \put(32, 48){\normalsize a) Joint Image-Map Generation}
        \put(18.5, 32.2){\normalsize b) Conditioned Map-to-Image Generation | Scene/Object-Level Control}
        \put(22.5, 14){\normalsize c) Conditioned Image-to-Map Generation | Emergent Perception}
    \end{overpic}
    \captionof{figure}{\textbf{Overview.} \method jointly generates aligned ego-perspective images and BEV maps (a). It also supports conditional generation for (b) fine-grained scene synthesis guided by map inputs and (c) 3D and BEV perception from perspective images.} 
    \label{fig:teaser}
\end{center}%
}]

\maketitle

\begin{abstract}
Diffusion models have emerged as powerful tools for generating diverse urban driving videos. %
However, existing approaches typically rely on predefined map layouts to guide generation, limiting their ability to synthesize novel scenes. 
We present \method, a unified framework for the joint generation of map layouts and perspective driving videos.
We first introduce a novel map representation that encodes road geometry, scene layout, and dynamic agent attributes. Represented in bird's-eye view, the map provides a spatially comprehensive and occlusion-free description of the scene, complementing the visual appearance captured by perspective videos.
Building on this, we propose a multimodal spatiotemporal diffusion transformer that denoises map and image latents together, enabling the simultaneous generation of visually realistic videos and structurally consistent scene annotations.
Extensive experiments demonstrate that \method achieves high-quality generation while maintaining strong structural and visual alignment between the generated maps and videos. Beyond joint generation, \method supports map-conditioned image generation, enabling precise control over ego-vehicle behavior, surrounding agents, and scene appearance as well as image-to-map generation for structured perception and scene understanding.
\end{abstract}
    
\section{Introduction}
\label{sec:intro}
Recent advances in generative modeling have become essential for the development of autonomous driving. In particular, diffusion models~\cite{ho2020denoising} show strong potential for generating realistic, controllable, and diverse driving scenarios \cite{hu2023gaia, gao2024vista, russell2025gaia}. These generations can be used to augment existing datasets with safety-critical scenarios that are difficult to capture in real-world driving. Additionally, diffusion models provide a solid foundation for data-driven simulation, allowing planning algorithms to be tested and evaluated in closed-loop settings~\cite{jia2024bench2drive, yang2025drivearena, zhou2025hugsim, yang2026resim}. 

Existing driving-scene generation methods largely focus on generating perspective videos. Some condition on the first frame~\cite{gao2024vista, chen2025drivinggpt, zhang2025epona, xia2026drivelaw}, while others use semantic guidance to provide more explicit control over scene content~\cite{lu2024wovogen, li2025uniscene, lu2025infinicube}. These approaches have achieved high visual fidelity and offer fine-grained control over the generated observations. However, their reliance on camera views or predefined scene layouts limits their ability to understand surrounding dynamics.
Generating entirely new scenes, therefore, often requires manually crafted layouts, resulting in heavy, multi-stage pipelines with limited information exchange.

On the other hand, bird's-eye-view (BEV) semantic maps provide a complementary representation for modeling dynamic driving scenes. Unlike camera images, which are limited by their field of view and occlusions, BEV maps offer a metric-scale and spatially comprehensive view of the environment, explicitly representing road geometry, vehicles, and their spatial relationships. This representation enables a clear understanding of road topology and traffic behaviors beyond the visible camera region, while providing a structured basis for modeling how the scene evolves over time. Conversely, traffic generation methods such as TrafficGen~\cite{feng2023trafficgen} model traffic behavior but neither produce sensor observations nor adequately capture the map temporal evolution, limiting their ability to provide realistic driving simulations.

Unlike previous methods, which treat sensor generation and scene generation as separate problems, we formulate them in a single generation framework: \method, a diffusion transformer that jointly denoises BEV semantic maps and perspective images. This allows the model to learn scene structure, visual appearance, and traffic-agent behavior simultaneously, encouraging consistent alignment between the generated maps and camera observations as the scene evolves. In addition, every generated video comes with synchronized annotations from the maps, which reduces the reliance on costly manual labeling for downstream autonomous driving tasks.

We first introduce a map representation that captures both static road structures and dynamic traffic agents, providing a top-down view of the scene. A dedicated map VAE encodes this representation into a compact latent space while preserving its spatiotemporal structure. Based on the encoded image and map latents, we then propose a diffusion transformer with multi-modal attention, allowing map and image tokens to exchange information throughout the denoising process. Furthermore, we employ a modality-masking strategy to enable conditional generation in either direction, letting the model generate images from provided maps or recover maps from images.

To validate our claims, we demonstrate the effectiveness of joint image-map generation through extensive experiments, showing strong visual generation quality, realistic scene dynamics, and cross-modal consistency. We further demonstrate the flexibility of our conditioning framework in several applications: users can directly edit BEV maps to customize driving scenarios and generate corresponding perspective images, or provide camera observations to recover structured maps, enabling semantic scene understanding from visual inputs.

Our main contributions are summarized as follows:
\begin{itemize}
    \item We propose \method, a unified diffusion transformer that jointly predicts synchronized BEV semantic maps and perspective images, combining structured scene generation and visual generation into a single model.
    
    \item We introduce a BEV map representation that captures both static road structures and dynamic agents, together with a map VAE adapted from a pretrained image VAE. This representation enables spatiotemporal scene modeling in a compact latent space while preserving vector attributes of the original map in metric space.

    \item We enable both joint generation of maps and images from noise and bidirectional conditional generation.
\end{itemize}
\section{Related Work}
\label{sec:related_work}
\noindent\textbf{Video Generation.}
{Diffusion-based world models have made significant progress in synthesizing realistic perspective videos for autonomous driving, ranging from early approaches such as GAIA \cite{hu2023gaia, russell2025gaia} to more recent methods that improve controllability~\cite{gao2024magicdrive, gao2025magicdrive, nvidia2025cosmosdrivedreams, nguyen2026pointmap} and extend generation to longer horizons~\cite{gao2024vista, zhang2025epona, xia2026drivelaw}.
Controlling the diffusion process is typically achieved via structured layouts (HD maps, 3D boxes) injected through ControlNet~\cite{zhang2023adding} or Adapter branches~\cite{mou2024t2i}. Cosmos-Drive-Dreams~\cite{nvidia2025cosmosdrivedreams} is a representative example: it trains a world foundation model for driving, and its layout-controlled model generates single-view video from HD maps and optional LiDAR depth videos. 
In all of these works, the layout is an input prior that must come from predefined logged data. Therefore, the distribution of the generated scene is bounded by what has been recorded or manually crafted, and the model cannot create novel road structures or traffic.}

\noindent\textbf{Scenario/BEV Generation.}
A separate line of work~\cite{pronovost2023scenario, sun2024drivescenegen, lu2024scenecontrol, chitta2024sledge, rowe2025scenario} focuses on generating scene layouts, \ie, lane graphs and agents. Such representations make road topology and agent states directly accessible, enabling explicit control over scene elements and providing information useful for motion planning and traffic simulation. Existing methods explore different representations and generation strategies. SLEDGE~\cite{chitta2024sledge} encodes lanes and agents with a raster-to-vector autoencoder and trains a diffusion model in its latent space, while ScenarioDreamer~\cite{rowe2025scenario} represents the scene fully as vectors to improve generation speed and quality.
Despite these advances, these methods lack visual grounding, as they generate only abstract representations without the corresponding camera observations.
Furthermore, they focus on single-timestep generation and delegate temporal evolution to external behavior simulations, rather than explicitly modeling temporally coherent sequences.

\newcommand{\cmark}{\textcolor{checkgreen}{\ding{51}}}
\newcommand{\xmark}{\textcolor{crossred}{\ding{55}}}
\newcommand{\omark}{\textcolor{gray}{$\circ$}}
\definecolor{checkgreen}{RGB}{34,139,34}
\definecolor{crossred}{RGB}{200,30,30}

\begin{table}[t]
    \centering
    \footnotesize
    \setlength{\tabcolsep}{3pt}
    \begin{tabular}{l ccccc}
        \toprule
        Method & Map & Agent & Image \\
        \midrule
        SLEDGE~\cite{chitta2024sledge}          & \cmark & \cmark & \xmark \\
        ScenarioDreamer~\cite{rowe2025scenario} & \cmark & \cmark & \xmark \\
        MagicDrive~\cite{gao2024magicdrive, gao2025magicdrive}     & \xmark & \xmark & \cmark \\
        Cosmos-Drive-Dreams~\cite{nvidia2025cosmosdrivedreams}     & \xmark & \xmark & \cmark \\
        \midrule
        UMGen~\cite{wu2025generating}           & \cmark & \cmark & \cmark \\
        Ours                                    & \cmark & \cmark & \cmark \\
        \bottomrule
    \end{tabular}
    \caption{Modalities covered by driving scene generation methods.}
    \label{tab:modality_comparison}
\end{table}

\noindent\textbf{Multi-modal Generation.}
The complementary limitations of video and scenario generation motivate models that produce scene structure and visual observations together.
Multi-modality has emerged as a prominent direction in generative modeling, with work exploring appearance and geometry~\cite{krishnan2025orchid} or video and audio~\cite{liu2026javisdit}. In driving scenes, connecting the two worlds has received less attention as existing approaches that address both tasks largely rely on cascading separate generators. 
For instance, DriveDreamer-2~\cite{zhao2025drivedreamer}, X-Scene~\cite{yang2026x}, and ScenarioControl~\cite{gao2026scenariocontrol} generate an initial scene from text prompts, project the resulting layout or occupancy into camera views, and use these projections as control signals for a video generation model. Such pipelines introduce bottlenecks of training and maintaining separate, task-specific models.

UMGen~\cite{wu2025generating} is the closest to our setting, as it generates ego action, map, traffic agents, and camera images within a single framework (see comparison in \Cref{tab:modality_comparison}).
However, it predicts scenes auto-regressively over discrete tokens using next-token prediction: within each frame, tokens are sampled in a fixed modality order, so generation remains a cascade at the frame level.
Moreover, UMGen relies on an additional diffusion decoder to achieve competitive image fidelity, which reintroduces a separate model, thereby weakening the motivation for a unified framework.

In contrast, we propose a unified diffusion transformer that jointly denoises BEV maps and perspective images in a continuous latent space. To make structured maps compatible with video diffusion, we introduce a rasterized BEV representation and adapt a dedicated map VAE to encode it into spatially organized latents. Our framework maintains spatiotemporal correspondence between map and image tokens. This enables both modalities to be denoised simultaneously and synchronously, allowing them to exchange information throughout the diffusion process rather than relying on separate inference stages.
\section{Method}
\label{sec:method}

\subsection{Problem Statement}
Our goal is to generate both the scene state as semantic maps $\{M_\tau\}_{\tau=1}^{T}$ and the camera perspective images $\{I_{C,\tau}\}_{\tau=1}^{T}$ over $T$ timesteps. The scene state comprises static street layouts (road, sidewalk, etc.) and 3D object bounding boxes for a comprehensive description of the scene’s dynamic and static elements in a fixed metric scale, while the camera images provide visual observation of the same scene. 
To achieve scalability, we build our proposal on top of a modern latent video diffusion model.

\begin{figure*}
    \centering
    \includegraphics[width=0.9\linewidth]{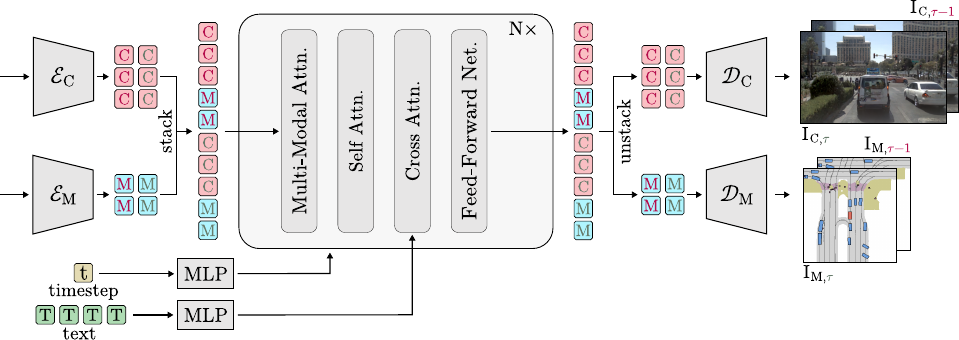}
    \caption{\textbf{Architecture overview.}
    \method operates in the latent space of frozen image and map VAEs. The two latents are tokenized separately. Each DiT block applies inter-modal attention between map and image tokens within a timestep, then intra-modal self-attention captures spatiotemporal dependencies, followed by text cross-attention and feed-forward layers. The denoised tokens are decoded back into perspective images and BEV maps.}
    \label{fig:architecture}
\end{figure*}

\subsection{BEV Map Representation}
\noindent\textbf{Rasterized Scene Representation.}
While significant progress has been made in designing latent representations of RGB videos~\cite{yang2025cogvideox, wan2025wan}, extending these spatial and temporal compressions to geometric layouts remains underexplored. A key challenge lies in the representation of map elements and agents, which are typically encoded as unstructured, variable-length collections of vectors, polylines, and polygons.

Toward this end, we propose encoding the scene state $\{M_\tau\}_{\tau=1}^{T}$ as rasterized BEV images $\{I_{M,\tau}\in \mathbb{R}^{H_M\times W_M\times C_M}\}_{\tau=1}^{T}$ centered on the ego-vehicle, where $H_M\times W_M$ denotes the spatial dimension of the map and $C_M$ is the number of raster channels. Each image consists of a set of binary masks, with separate channels for lanes, roads, crosswalks, walkways, vehicles, and pedestrians. In addition to these masks, we explicitly store agent-specific attributes within the pixels they occupy. Specifically, each agent is represented by its existence probability $p$, center location $(x, y, z)$, biternion of heading angle $(cos{\theta}, sin{\theta})$, bounding box dimensions $(l, w, h)$, and velocity $v$, resulting in 10-dimensional features per agent class.

\begin{figure}
    \centering
    \includegraphics[width=1\linewidth]{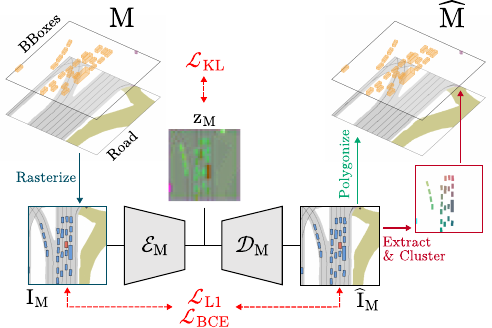}
    \caption{\textbf{Encoding and decoding of the map representation.} An input map $M$, consisting of road polygons and agent bounding boxes, is first rasterized into an orthographic, multi-channel grid $I_M$. The map VAE encodes $I_M$ into a structured latent code $\mathbf{z}_M$. During decoding, the reconstructed grid $\hat{I}_M$ is converted back into a vectorized map $\hat{M}$ by clustering and extracting agent instances using their pixel values and polygonizing road regions. A diffusion model then operates in the learned latent space to generate novel map layouts.}
    \label{fig:map_vae}
\end{figure} 

\noindent\textbf{Map VAE.}
Since $I_M$ is represented as a 2D grid, it is compatible with RGB VAEs and requires only minor modifications: the input and output layers need to accommodate $C_M$ channels instead of the standard three RGB channels. This offers inherited advantages: first, pretrained weights provide a strong initialization, enabling faster convergence compared to training a map VAE from scratch. Second, the VAE's design is preserved and reused as is, including its spatial and temporal compression strategies. Finally, the latent tokens follow a regular 2D grid structure, so standard positional encodings (2D, 3D, sinusoidal or RoPE~\cite{su2024roformer}) can be directly applied. This eliminates the need for additional mechanisms to handle instance permutation, such as explicit token ordering~\cite{rowe2025scenario}, permutation-invariant losses~\cite{chitta2024sledge}, or storing agent identifiers~\cite{wu2025generating}.
During inference, both road semantic and agent attributes can be recovered by directly querying the corresponding pixels, thus avoiding any additional detection head~\cite{chitta2024sledge}. An overview of the map VAE architecture and its representations is provided in \Cref{fig:map_vae}. Further implementation details are available in the supplementary material.

\subsection{Diffusion Transformer}
\label{subsec:diff_transformer}
As illustrated in \Cref{fig:architecture}, our framework is built upon a model that jointly generates perspective images and BEV maps while maintaining scalability. Diffusion Transformers (DiT) provide a natural foundation for this design~\cite{peebles2023scalable, esser2024scaling}, as the transformer architecture enables flexible-length multi-modal fusion.

\noindent\textbf{Tokenizaton.}
Each modality has its own patch embedding and output head, which convert between its latent representation and a sequence of tokens.
Given the map and image latents, we tokenize them separately and concatenate the resulting sequences along the sequence dimension before feeding them into the transformer.

\noindent\textbf{Multi-modal Attention.}
To facilitate information exchange between the two modalities, we introduce a multi-modal attention layer that allows map and image tokens from the same timestep to attend to one another.
As the map is represented in BEV while the image is in camera perspective, directly aligning the two typically requires explicit geometric transformations that involve depth data, which is unavailable in our setting.
Instead, we let the model reason cross-view correspondences implicitly from training samples, guided by two design choices.
First, we add learnable positional embeddings to the spatial tokens of both modalities, providing spatial cues that help the attention mechanism establish correspondences.
Second, we keep the map always ego-centered and ego-oriented (\ie the ego vehicle at the map center with its heading pointing upward in the map). This ensures a consistent spatial relationship between the BEV and camera view, allowing the attention mechanism to learn cross-view correspondences without explicit depth estimation or geometric projection.

\noindent\textbf{Self-Attention.}
In addition to cross-modal information exchange, we use intra-modal self-attention and feed-forward networks to capture the spatiotemporal structure of each modality. Applied independently to the map and image token sequences, this layer allows each modality to learn its own spatial dependencies and temporal evolution. We encode token positions using 3D RoPE~\cite{su2024roformer} across the temporal and spatial dimensions (time, height, and width).
Temporal synchronization between the two modalities is then maintained through the shared temporal compression ratio in the map and video VAEs, timestep-wise multi-modal attention, and consistent temporal indices in 3D RoPE. 

\noindent\textbf{Conditional Generation with Mask.}
Beyond joint generation, our framework supports conditional generation through a masked training formulation, extending the idea of image inpainting from masking a portion of the image to an entire modality instead. Specifically, a binary mask is concatenated with the latent input along the channel dimension to indicate which modality is provided as conditioning and which has to be generated.
This process can be formulated probabilistically as sampling from the conditional distributions $p_\theta(\textbf{z}_C|\textbf{z}_M)$ for map-to-image and $p_\theta(\textbf{z}_M|\textbf{z}_C)$ for image-to-map, while joint generation is modeled by $p_\theta(\textbf{z}_C, \textbf{z}_M)$.
During diffusion training and sampling, the conditioning stream is replaced at each timestep with its corresponding clean version, while the other modality is progressively denoised.

\subsection{Training}
We first train the map VAE on rasterized BEV sequences. Our VAE uses 3D causal convolutions to model scene dynamics and achieve both spatial and temporal compression. 
We initialize the model from the pretrained VAE of Wan 2.1~\cite{wan2025wan}. The objective includes $\mathcal{L}_{\mathrm{BCE}}$ on the mask channels, $\mathcal{L}_{L1}$ on the agent property channels, and a $\mathcal{L}_{\mathrm{KL}}$ divergence regularization term. These losses are weighted by coefficients of 1, 10, and $10^{-6}$, respectively. We fine-tune the VAE for 200k iterations with a total batch size of 16, using AdamW with a learning rate of $1 \times 10^{-4}$ on GPUs equivalent to 4$\times$ H200.

Next, we train the DiT in the latent spaces of $I_C$ and $I_M$ using rectified flow ~\cite{lipman2023flow,liu2023flow}. Given Gaussian noises $\epsilon_C,\epsilon_M\sim\mathcal{N}(\mathbf{0},\mathbf{I})$, timestep $t\in[0,1]$, and the latent variables $\mathbf{z}_C, \mathbf{z}_M$ extracted from the frozen VAEs, we interpolate each latent along a straight path:
\begin{equation}
    \mathbf{z}_{*,t} = (1-t)\,\mathbf{z}_* + t\epsilon_*,
    \qquad
    *\in{\{C, M\}}.
\end{equation}
The DiT $(\hat{\mathbf{v}}_C, \hat{\mathbf{v}}_M) =v_\theta(\mathbf{z}_{C,t}, \mathbf{z}_{M,t}, t, \mathbf{c})$ takes both noisy latents, the timestep, and the text condition $\mathbf{c}$, and jointly predicts the two velocities. Training minimizes the sum of the map loss and the image loss:
\begin{equation}
    \mathcal{L}=\mathbb{E}\big\|\hat{\mathbf{v}}_C-(\epsilon_C -\mathbf{z}_C)\big\|_2^2+\mathbb{E}\big\|\hat{\mathbf{v}}_M-(\epsilon_M-\mathbf{z}_M)\big\|_2^2.
\end{equation}
We use Wan 2.1 T2V-1.3B~\cite{wan2025wan} as our backbone for training, while keeping both VAEs and the text encoder~\cite{raffel2020exploring} frozen. During training, we sample the flow timestep $t$ from a logit-normal distribution with a shift parameter $s=3$. To enable classifier-free guidance, we randomly drop the text condition with a probability of $10\%$. 
We optimize the model using AdamW with a learning rate of $1 \times 10^{-4}$ and a weight decay of $1 \times 10^{-2}$. Training runs for 300k iterations with a batch size of 32, using GPUs equivalent to 4$\times$ H200. At inference time, we use 25 sampling steps and a guidance scale of 4.5.
\section{Experiments}

\begin{figure*}
\def\fgsize{0.12}    %
\def\imgsize{0.2}   %
\def\tcolw{0.02}     %

\centering
\setlength{\tabcolsep}{0.002\linewidth}
\renewcommand{\arraystretch}{1.5}
\newcolumntype{T}{>{\centering\arraybackslash}m{\tcolw\textwidth}}
\newcolumntype{M}{>{\centering\arraybackslash}m{\fgsize\textwidth}}
\newcolumntype{I}{>{\centering\arraybackslash}m{\imgsize\textwidth}}

\begin{tabular}{TMIMIMI}
    \rotatebox{90}{\footnotesize $t=0\,\mathrm{s}$} &
    \includegraphics[width=\fgsize\textwidth]{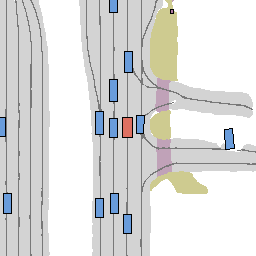} &
    \includegraphics[width=\imgsize\textwidth]{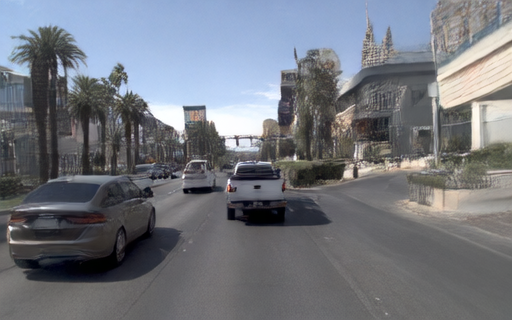} &
    \includegraphics[width=\fgsize\textwidth]{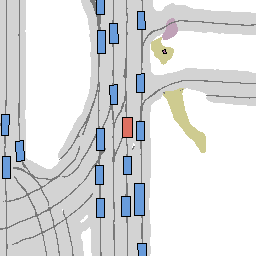} &
    \includegraphics[width=\imgsize\textwidth]{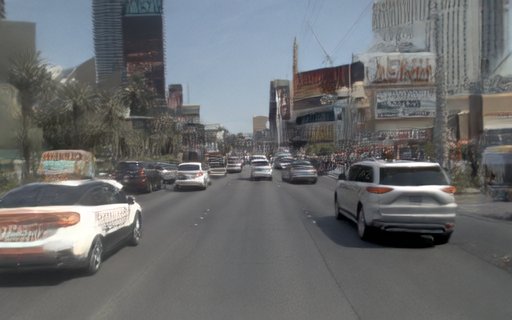} &
    \includegraphics[width=\fgsize\textwidth]{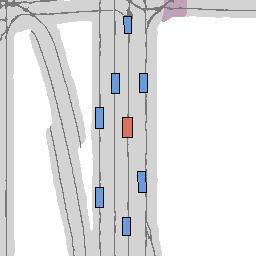} &
    \includegraphics[width=\imgsize\textwidth]{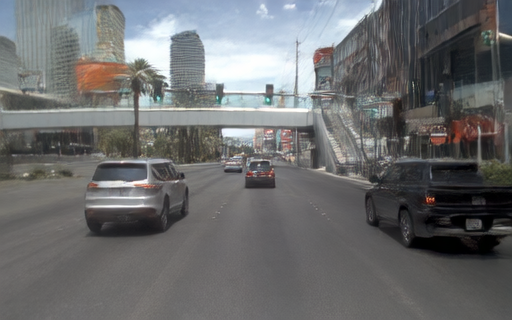}\\

    \rotatebox{90}{\footnotesize $t=1\,\mathrm{s}$} &
    \includegraphics[width=\fgsize\textwidth]{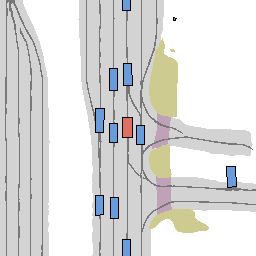} &
    \includegraphics[width=\imgsize\textwidth]{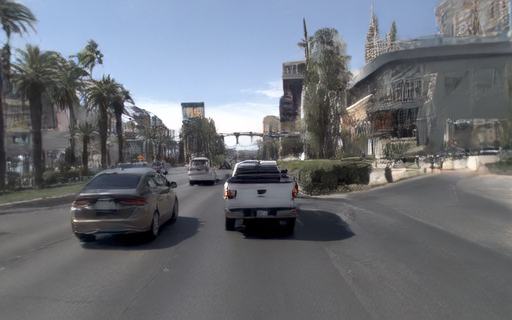} &
    \includegraphics[width=\fgsize\textwidth]{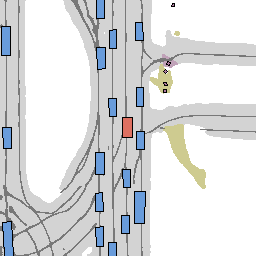} &
    \includegraphics[width=\imgsize\textwidth]{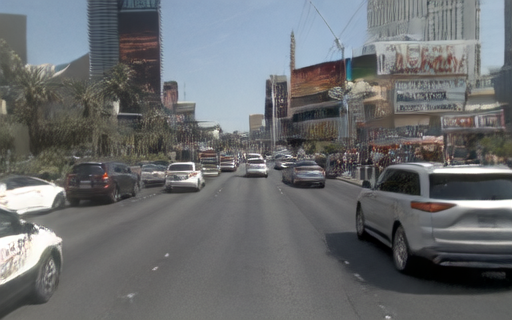} &
    \includegraphics[width=\fgsize\textwidth]{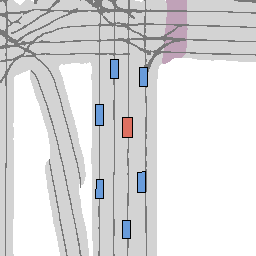} &
    \includegraphics[width=\imgsize\textwidth]{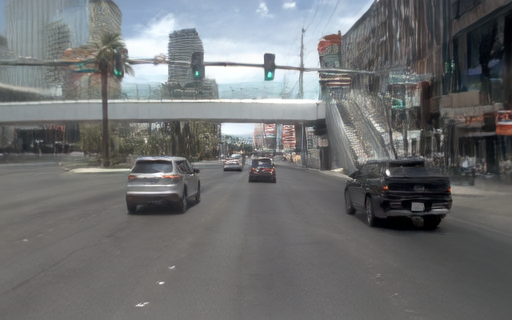}\\

    \rotatebox{90}{\footnotesize $t=2\,\mathrm{s}$} &
    \includegraphics[width=\fgsize\textwidth]{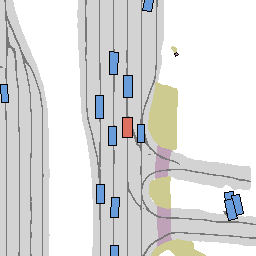} &
    \includegraphics[width=\imgsize\textwidth]{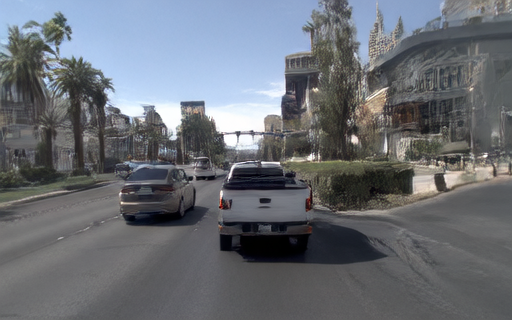} &
    \includegraphics[width=\fgsize\textwidth]{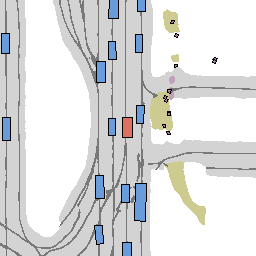} &
    \includegraphics[width=\imgsize\textwidth]{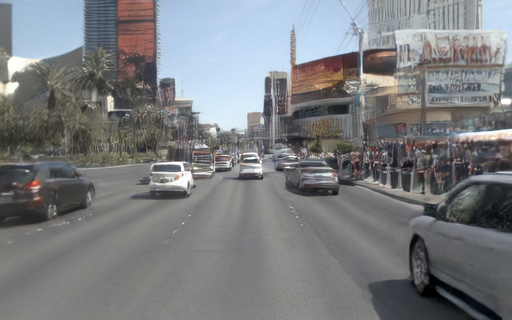} &
    \includegraphics[width=\fgsize\textwidth]{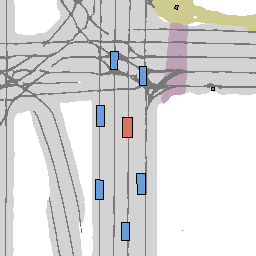} &
    \includegraphics[width=\imgsize\textwidth]{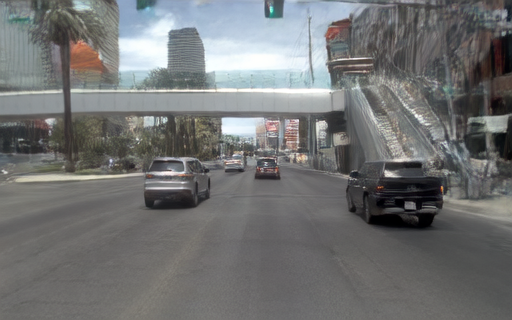}\\
\end{tabular}
\caption{\textbf{Generated multi-modal driving scenes.} Each pair shows the generated BEV map and front-camera frame. Time advances from top to bottom, as the scene evolves from the ego vehicle's perspective.}
\label{fig:joint_generation}
\end{figure*}
In this section, we first introduce the datasets used for training. We then evaluate the map VAE in \Cref{subsec:eval_map_vae} and the DiT in \Cref{subsec:eval_gen}, followed by an ablation study of the model components in \Cref{subsec:abla}.

\subsection{Datasets}
We train and evaluate \method on nuPlan~\cite{karnchanachari2024towards}, using the front-facing camera and a $64\,m \times 64\,m$ BEV map centered on the ego vehicle. We convert the dataset into a unified format using py123D~\cite{dauner2026123d}, providing a common data representation and processing pipeline that can be readily extended to other widely used driving datasets~\cite{sun2020scalability, caesar2020nuscenes, wilson2023argoverse}.

\subsection{Map Reconstruction}
\label{subsec:eval_map_vae}
\noindent\textbf{Metrics.}
We evaluate the reconstruction performance of our map VAE using segmentation metrics: per-class and mean IoU. Moreover, to assess the accuracy of agent attribute regression, we measure the $L_2$ distance (in meters) between the center of each predicted object and the center of its nearest ground-truth object of the same class.

\noindent\textbf{Baselines.} We compare our proposal to an unmodified pretrained RGB VAE applied to a color-coded rendering of the map: each decoded pixel is assigned to the class with the nearest color in the palette. This isolates the benefit of our multi-channel representation over simply reusing RGB color space. In addition, we report reconstruction results of SLEDGE~\cite{chitta2024sledge}, a raster-to-vector VAE. It is worth mentioning that SLEDGE is the closest map-specific latent encoder method to our framework.

\noindent\textbf{Results.}
\Cref{tab:map_reconstruction} shows that our map VAE reconstructs both scene structure and agents better than the two baselines and achieves the highest mIoU. Compared to SLEDGE, it also localizes agents far more accurately, reducing the position error from $1.25$\,m to $0.12$\,m for vehicles and from $0.88$\,m to $0.30$\,m for pedestrians. 
At our map resolution, vehicles and pedestrians occupy only a few pixels, making their IoU particularly sensitive to small spatial offsets. Since our agents are decoded into bounding boxes and re-rasterized, whereas the RGB VAE is scored directly on its decoded pixels, our IoU is lower on these classes. In return, our representation recovers explicit object attributes, which are not directly accessible from the RGB VAE.
In addition to its reconstruction quality, our VAE configuration (compression factor of \textbf{384}: $4\times$ temporal, $8^2\times$ spatial, $1.5\times$ channel) achieves twice the video compression efficiency of SLEDGE (compression factor of \textbf{192}: $1\times$ temporal, $32^2\times$ spatial, $0.1875\times$ channel).

\begin{table}
    \centering
    \resizebox{\linewidth}{!}{%
    \begin{tabular}{lcccccccc}
    \toprule
        \multirow{2}{*}{Method} & \multicolumn{6}{c}{Segmentation$\uparrow$} & \multicolumn{2}{c}{Regression$\downarrow$}\\
        \cmidrule(lr){2-7}
        \cmidrule(lr){8-9}
        & R & X & S & V & P & mIoU & V & P\\
    \midrule
        RGB VAE~\cite{podell2024sdxl} & 82.17 & 84.95 & 95.78 & \textbf{95.70} & \textbf{72.83} & 86.29 & - & -\\
        SLEDGE~\cite{chitta2024sledge} & 92.57 & - & - & 55.67 & 31.92 & 60.05 & 1.2486 & 0.8836\\
        Our map VAE & \textbf{99.57} & \textbf{95.04} & \textbf{96.95} & 92.72 & 52.97 & \textbf{87.45} & \textbf{0.1249} & \textbf{0.2994}\\
    \bottomrule
    \end{tabular}}
    \caption{Map reconstruction results on nuPlan validation set. We report IoU for class segmentation and object distance in meters. The labels are defined as follows: Roads (R), Crosswalks (X), Walkways (S), Vehicles (V), and Pedestrians (P). *SLEDGE's mIoU averages only three available classes.}
    \label{tab:map_reconstruction}
\end{table}

\subsection{Scene Generation}
\label{subsec:eval_gen}

\noindent\textbf{Metrics.}
We evaluate our model along three dimensions: scene-level visual quality, agent-level realism, and cross-modal consistency.
First, we evaluate the visual quality of the generated perspective videos with FID~\cite{heusel2017gans} and FVD~\cite{unterthiner2018towards}. 
For BEV map generation, following Chitta~\etal~\cite{chitta2024sledge}, we compute FID and FVD on the generated rasterized maps. We further evaluate their generative quality using Precision and Recall, following the improved generative metrics introduced in~\cite{kynkaanniemi2019improved}.

Second, we assess agent-level distributional realism by computing the Jensen–Shannon divergence (JSD) between the attribute distributions of generated and real vehicles, following~\cite{lu2024scenecontrol, rowe2025scenario}. To assess physical plausibility, we additionally report two common-sense metrics: \emph{collision rate}, the fraction of scenes in which the oriented bounding boxes of at least two agents overlap, and the \emph{off-road rate}, the fraction of vehicles whose center lies outside the drivable area of the generated map.

Finally, we evaluate the alignment between generated images and their corresponding maps using fine-tuned off-the-shelf models: MonoCoP~\cite{zhang2026unleashing} and BEVFusion~\cite{liu2023bevfusion}. Specifically, we feed the generated images to these models and compare their predictions against the generated maps on object detection and BEV segmentation tasks.
For object detection, we report mAP using center-distance thresholds of $\{0.5, 1, 2, 4\}\,m$, following the nuScenes convention~\cite{caesar2020nuscenes}. Using MonoCoP, we additionally report IoU in both the 2D perspective and BEV views. For segmentation, we report BEVFusion's IoU for the road and crosswalk classes. The evaluation is restricted to objects and semantic elements within the perspective camera's field of view.

\noindent\textbf{Baselines.}
Due to the limited availability of multi-modal baselines, we consider UMGen~\cite{wu2025generating} as our main competitor. 
We additionally consider SLEDGE~\cite{chitta2024sledge} and ScenarioDreamer~\cite{rowe2025scenario} as baselines for map generation. 

\begin{figure}

\centering
\setlength{\tabcolsep}{0.002\linewidth}
\begin{tabular}{lcc}
    UMGen\\
    \includegraphics[width=0.32\linewidth]{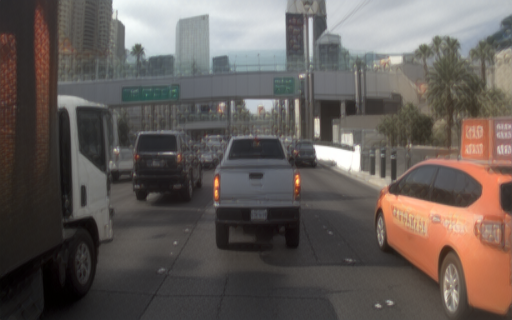} & \includegraphics[width=0.32\linewidth]{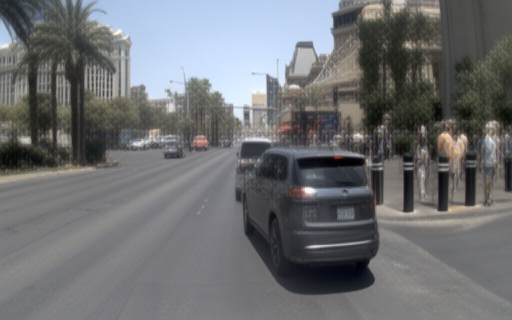} & 
    \includegraphics[width=0.32\linewidth]{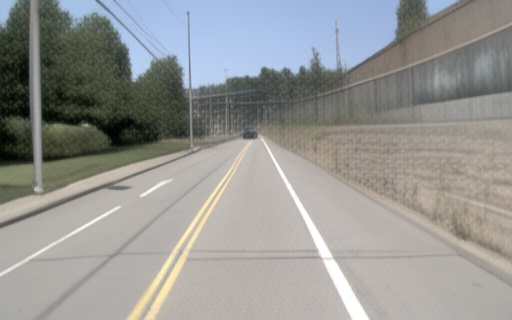}\\
    Ours\\
    \includegraphics[width=0.32\linewidth]{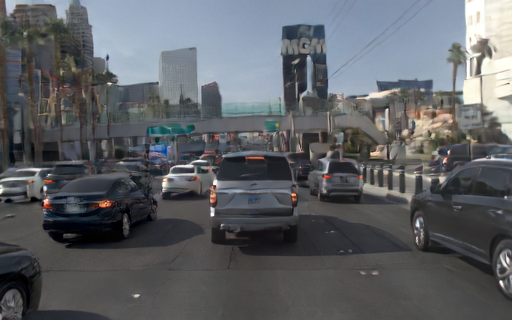} & \includegraphics[width=0.32\linewidth]{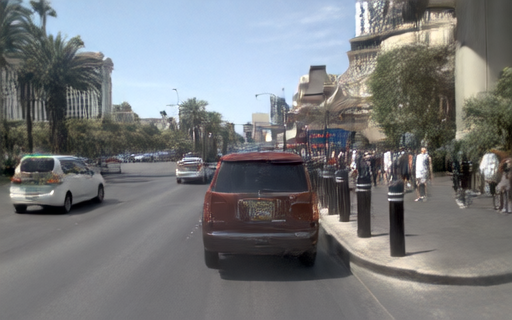} & 
    \includegraphics[width=0.32\linewidth]{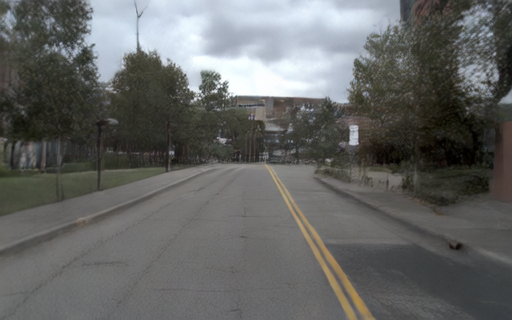}\\

\end{tabular}
\caption{Qualitative comparison with UMGen on nuPlan unconditional generation.}
\label{fig:image_comparison}
\end{figure} 
\begin{figure}[t]
\centering
\setlength{\tabcolsep}{2pt}
\renewcommand{\arraystretch}{0.9}
\begin{tabular}{ccc}
    Input image & Pred. Map & Overlaid image\\
    \includegraphics[height=1.8cm,keepaspectratio]{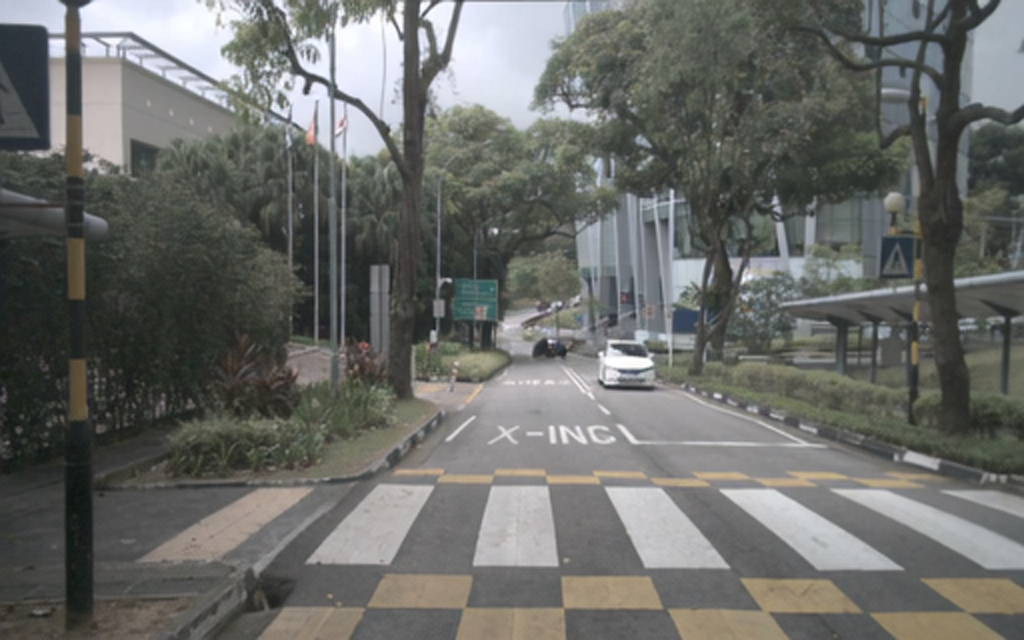} & 
    \includegraphics[height=1.8cm,keepaspectratio]{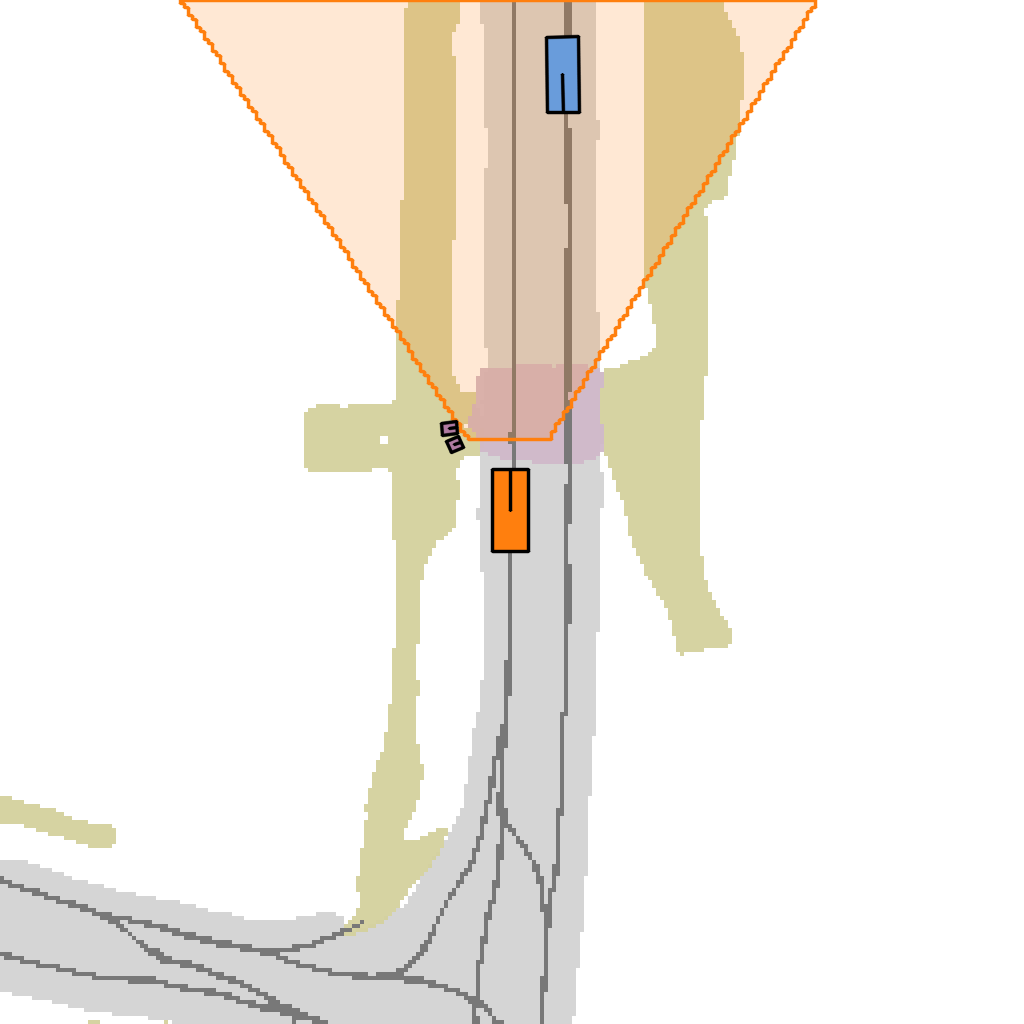} & 
    \includegraphics[height=1.8cm,keepaspectratio]{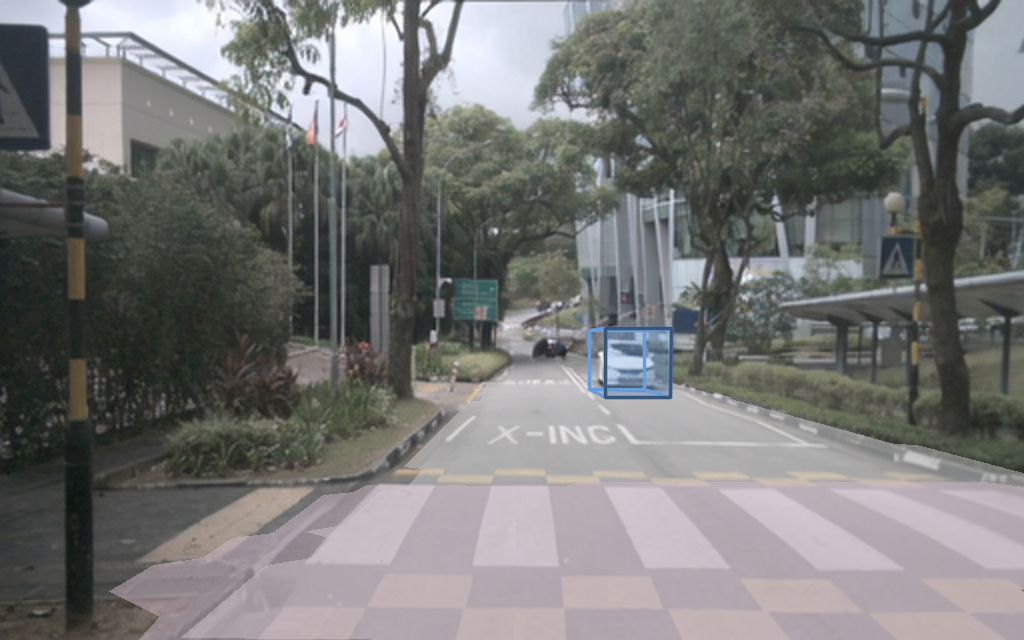} \\
    \includegraphics[height=1.8cm,keepaspectratio]{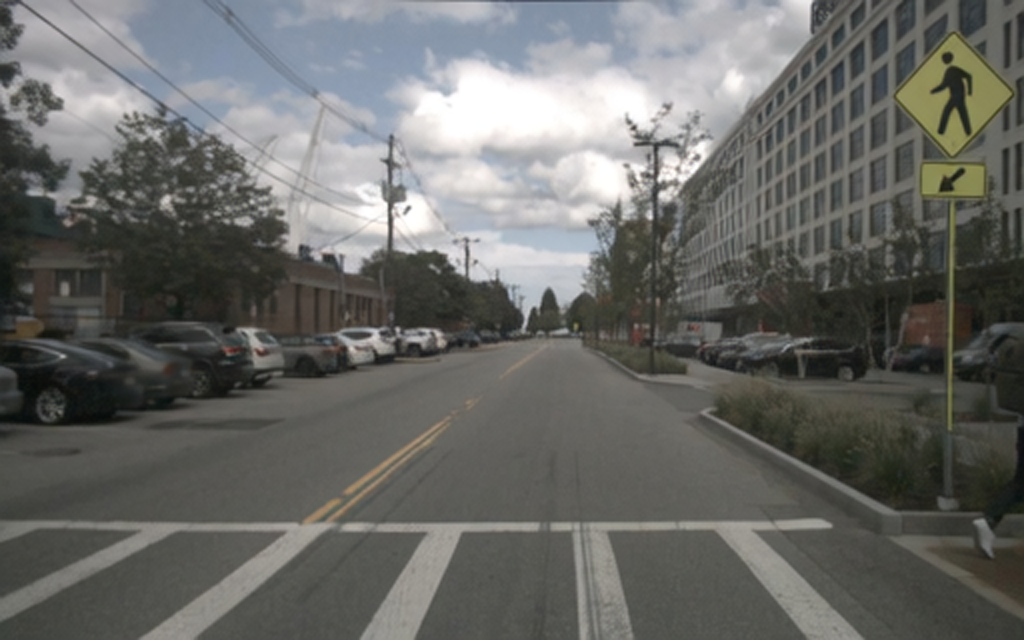} & 
    \includegraphics[height=1.8cm,keepaspectratio]{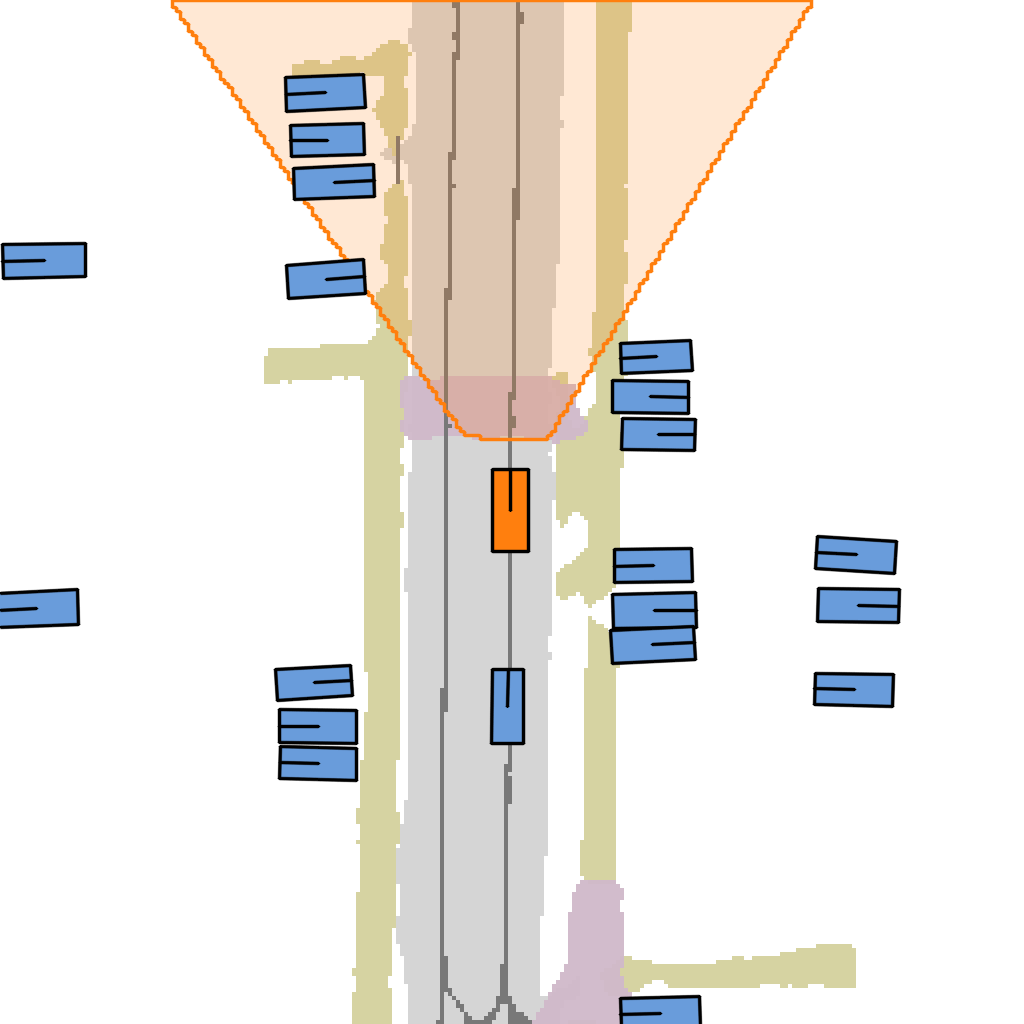} & 
    \includegraphics[height=1.8cm,keepaspectratio]{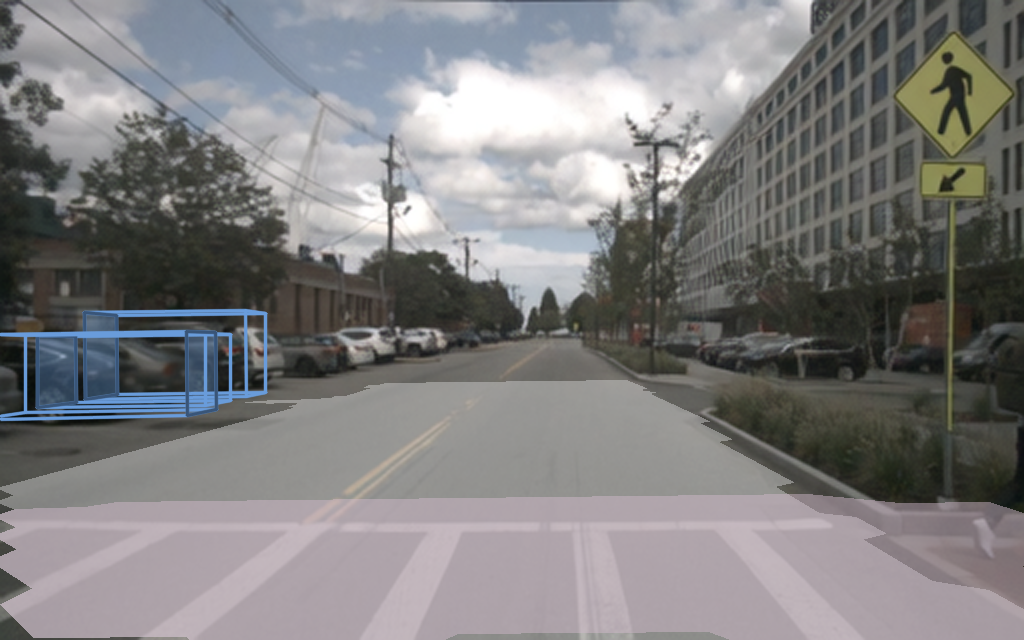} \\
\end{tabular}
\caption{\textbf{Scene perception via image-to-map generation.} The \emph{Overlaid image} column shows the predicted semantics and bounding boxes projected back into the camera view.}
\label{fig:cond_generation}
\end{figure}

\noindent\textbf{Results.}
\noindent\textit{Scene Generation.}
\Cref{fig:joint_generation} illustrates generated scenes over time, showing how the BEV maps and front-camera images evolve coherently. Notably, the generated maps cover regions beyond the camera's field of view while maintaining spatial plausibility in unseen areas: road lanes continue smoothly, intersections and walkways retain their overall structure, and agents follow coherent trajectories over time.
As shown in \Cref{tab:image_map_generation}, \method outperforms UMGen in both FID and FVD for the image and map modalities. While maintaining similar precision, \method increases map recall from 24 to 58, indicating better coverage of the real map distribution.
On the other hand, SLEDGE cannot model temporal evolution on the map.
\Cref{fig:image_comparison} provides a qualitative comparison with UMGen. While UMGen exhibits blurry frames and blocky artifacts, \method produces sharper images with better-preserved visual details.

\noindent\textit{Agent Generation.}
\Cref{tab:agent_generation} evaluates the generated vehicles. In terms of attribute distributions, \method achieves competitive performance, obtaining the lowest JSD for vehicle length while remaining stable across the other attributes. For the common-sense metrics, which are non-reference, we report ground-truth statistics: collision rate at 0.52\% and off-road rate at 10.82\%.
\method achieves an off-road rate of 12.57\%, the closest to ground truth among the compared methods. Its collision rate is the second lowest, on par with UMGen.

\noindent\textit{Cross-modal alignment.} We report cross-modal alignment results in \Cref{tab:image_map_alignment}, where \method outperforms UMGen across all five metrics. For static elements, our method achieves substantial improvements in crosswalk and road alignment.  We observe similar gains for dynamic agents, with higher IoU and mAP for vehicle alignment.

\begin{table}
    \centering
    \resizebox{0.85\linewidth}{!}{%
    \begin{tabular}{lcccccc}
    \toprule
        \multirow{2}{*}{Method} & \multicolumn{2}{c}{Image} & \multicolumn{4}{c}{Map}\\
        \cmidrule(lr){2-3}
        \cmidrule(lr){4-7}
         & FID$\downarrow$ & FVD$\downarrow$ & FID$\downarrow$ & FVD$\downarrow$ & Prec.$\uparrow$ & Rec.$\uparrow$\\
    \midrule
        SLEDGE~\cite{chitta2024sledge} & - & - & 44.28 & - & 59.82 & 48.28\\
        UMGen~\cite{wu2025generating} & 53.26 & 453.82 & 62.59 & 236.05 & 60.55 & 24.78\\
        Ours & \textbf{33.35} & \textbf{314.93} & \textbf{40.04} & \textbf{207.98} & \textbf{60.66} & \textbf{58.40}\\
    \bottomrule
    \end{tabular}}
    \caption{Perspective image and BEV map generation results on nuPlan.}
    \label{tab:image_map_generation}
\end{table}
\begin{table}
    \centering
    \resizebox{\linewidth}{!}{%
    \begin{tabular}{lcccccc}
    \toprule
        \multirow{2}{*}{Method} & \multicolumn{4}{c}{JSD$\downarrow$} & \multicolumn{2}{c}{Common Sense}\\
        \cmidrule(lr){2-5}
        \cmidrule(lr){6-7}
         & Near Dist. & Length & Width & Velocity & Collision$\downarrow$ & Off-road\\
    \midrule
        SLEDGE~\cite{chitta2024sledge} & 0.27 & 4.90 & 4.76 & 1.02 & 13.39 & 7.72\\
        S. Dreamer~\cite{rowe2025scenario} & \textbf{0.11} & 2.78 & \textbf{0.61} & \textbf{0.27} & 9.23 & 17.90\\
        UMGen~\cite{wu2025generating} & 0.25 & \underline{2.49} & \underline{0.72} & 1.96 & \textbf{3.86} & 0.72\\
        Ours & \underline{0.12} & \textbf{0.65} & 0.88 & \underline{0.67} & \underline{4.17} & 12.57\\
    \bottomrule
    \end{tabular}}
    \caption{Vehicle bounding box generation results on nuPlan.}
    \label{tab:agent_generation}
\end{table}

\begin{figure*}[t]
\centering

\begin{subfigure}[b]{0.32\textwidth}
    \centering
    \setlength{\tabcolsep}{1pt}
    \begin{tabular}{cc}
        \includegraphics[width=0.32\linewidth]{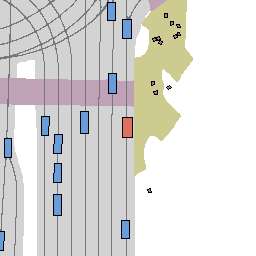} &
        \includegraphics[width=0.32\linewidth]{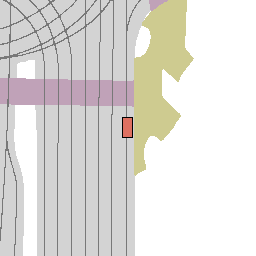} \\
        \includegraphics[width=0.5\linewidth]{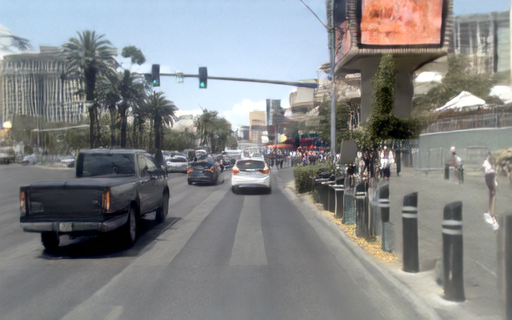} &
        \includegraphics[width=0.5\linewidth]{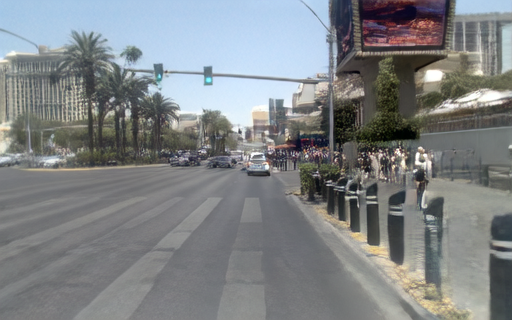} \\
    \end{tabular}
    \vspace{-5pt} 
    
    \caption{Agent Control: Remove Vehicles}
    \label{fig:agent_control}
\end{subfigure}
\hfill
\begin{subfigure}[b]{0.32\textwidth}
    \centering
    \setlength{\tabcolsep}{1pt}
    \begin{tabular}{cc}
        \includegraphics[width=0.32\linewidth]{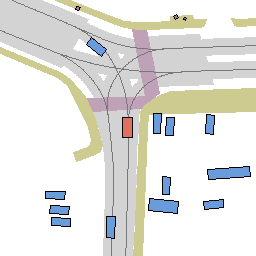} &
        \includegraphics[width=0.32\linewidth]{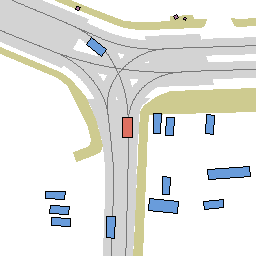} \\
        \includegraphics[width=0.5\linewidth]{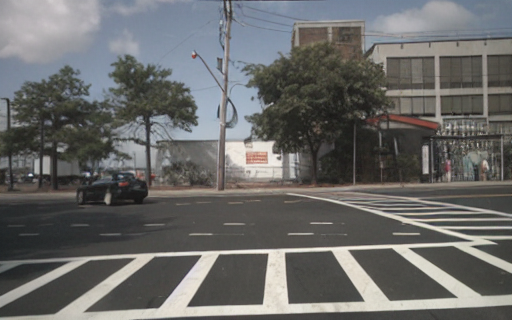} &
        \includegraphics[width=0.5\linewidth]{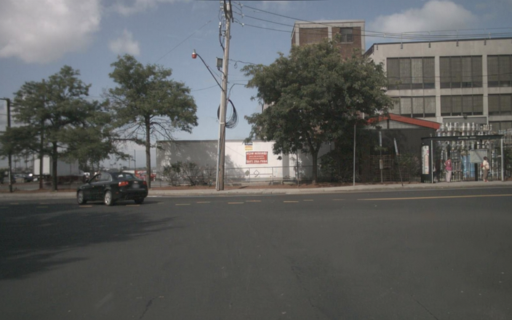} \\
    \end{tabular}
    \vspace{-5pt} 
    
    \caption{Road Control: Remove Crosswalk}
    \label{fig:road_control}
\end{subfigure}
\hfill
\begin{subfigure}[b]{0.32\textwidth}
    \centering
    \setlength{\tabcolsep}{1pt}
    \begin{tabular}{cc}
        \includegraphics[width=0.32\linewidth]{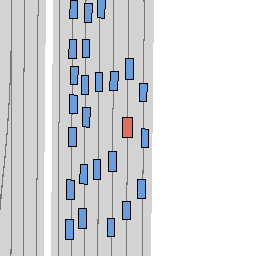} &
        \includegraphics[width=0.5\linewidth]{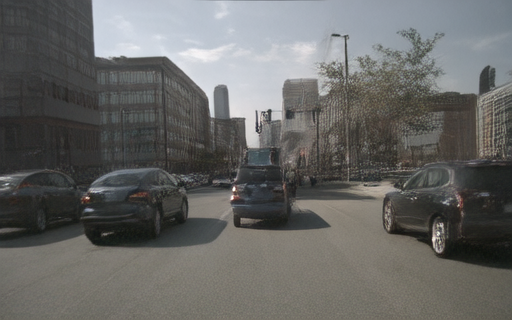} \\
        \includegraphics[width=0.5\linewidth]{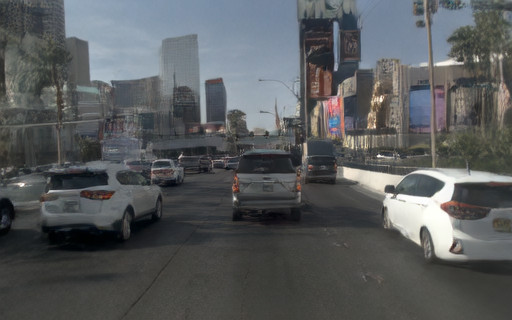} &
        \includegraphics[width=0.5\linewidth]{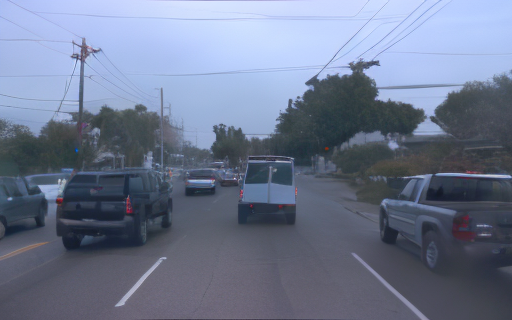} \\
    \end{tabular}
    \vspace{-5pt} 
    
    \caption{Appearance Control: Change Dataset}
    \label{fig:appearance_control}
\end{subfigure}

\vspace{0.5em} %

\begin{subfigure}[b]{0.49\textwidth}
    \centering
    \setlength{\tabcolsep}{1pt}
    \begin{tabular}{ccc}
        \includegraphics[width=0.2\linewidth]{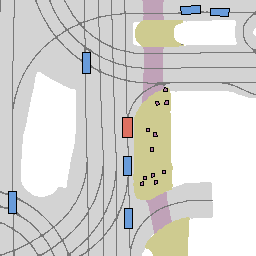} &
        \includegraphics[width=0.2\linewidth]{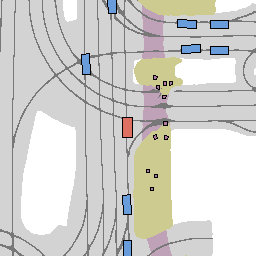} &
        \includegraphics[width=0.2\linewidth]{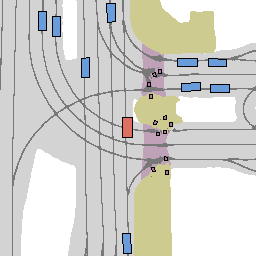} \\
        \includegraphics[width=0.33\linewidth]{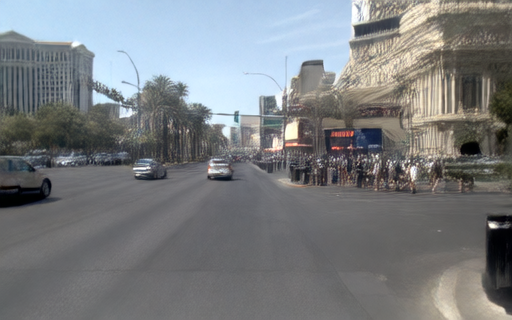} &
        \includegraphics[width=0.33\linewidth]{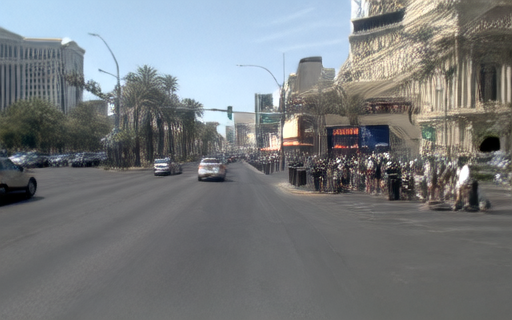} &
        \includegraphics[width=0.33\linewidth]{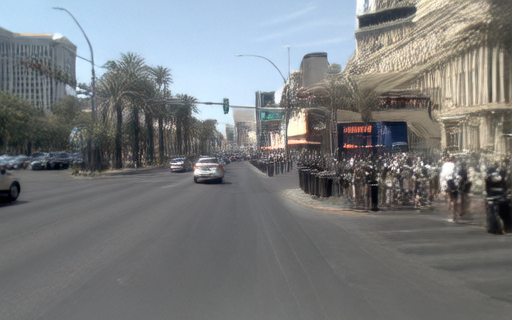} \\
    \end{tabular}
    \vspace{-5pt}
    
    \caption{Ego Control: Go straight}
    \label{fig:ego_straight}
\end{subfigure}
\hfill
\begin{subfigure}[b]{0.49\textwidth}
    \centering
    \setlength{\tabcolsep}{1pt}
    \begin{tabular}{ccc}
        \includegraphics[width=0.2\linewidth]{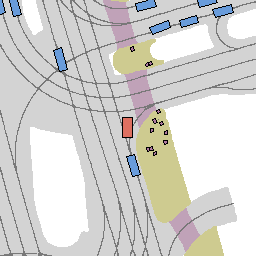} &
        \includegraphics[width=0.2\linewidth]{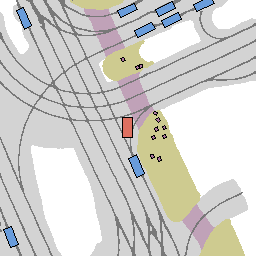} &
        \includegraphics[width=0.2\linewidth]{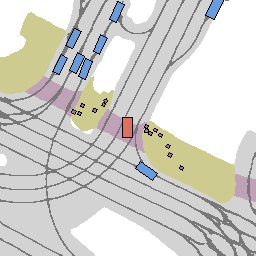} \\
        \includegraphics[width=0.33\linewidth]{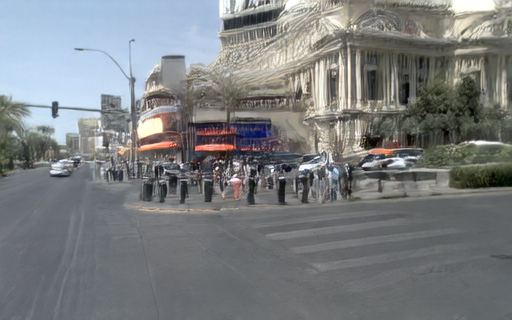} &
        \includegraphics[width=0.33\linewidth]{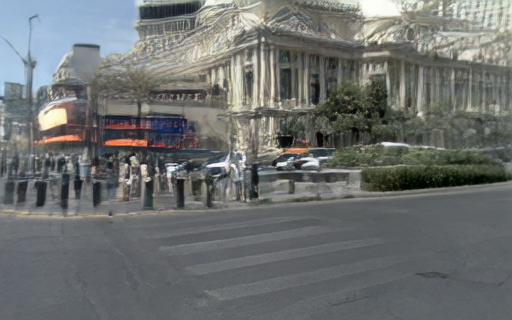} &
        \includegraphics[width=0.33\linewidth]{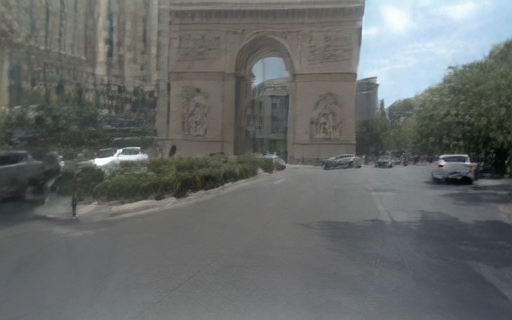} \\
    \end{tabular}
    \vspace{-5pt}
    \caption{Ego Control: Turn right}
    \label{fig:ego_turn}
\end{subfigure}

\vspace{0.4em}
\caption{\textbf{Map-controlled generation.}
\method follows user-specified controls at four granularities: agent-level, road-level, global appearance, and ego-action.}
\label{fig:scene_editing}
\end{figure*}

\subsection{Ablation}
\label{subsec:abla}

\begin{table}
    \centering
    \resizebox{\linewidth}{!}{%
    \begin{tabular}{lccccc}
    \toprule
        \multirow{2}{*}{Method} & Vehicle & Vehicle & Vehicle & Road & Crosswalk\\
        & mAP$\uparrow$ & BEV IoU$\uparrow$ & 2D IoU$\uparrow$ & IoU$\uparrow$ & IoU$\uparrow$\\
    \midrule
        UMGen~\cite{wu2025generating} & 12.29 & 15.07 & 19.79 & 81.51 & 26.40\\
    \midrule
        Ours & \textbf{19.00} & \textbf{31.12} & \textbf{34.98} & \textbf{88.81} & \textbf{48.86}\\
        w/o multi-modal attn & 0.20 & 2.33 & 3.03 & 60.79 & 3.46 \\
        w/o P.E. & 2.88 & 11.25 & 12.99 & 80.24 & 37.03\\
    \bottomrule
    \end{tabular}}
    \caption{Image-map alignment results on nuPlan.}
    \label{tab:image_map_alignment}
\end{table}

We present ablation results in the same \Cref{tab:image_map_alignment}, focusing on two components that contribute to cross-modal alignment. Removing multi-modal attention leads to a substantial degradation in alignment, indicating that joint denoising with a shared objective alone is insufficient to establish correspondence between images and maps. Removing positional embeddings also causes a pronounced performance drop, particularly for dynamic agents. This highlights the importance of positional information in helping the attention mechanism capture precise spatial correspondences across modalities.
\section{Applications}
By keeping one modality noise-free while denoising the other, the masked formulation of \Cref{subsec:diff_transformer} enables two conditional modes: map-to-image and image-to-map generation.

\noindent\textbf{Map-to-Image Generation.}
\Cref{fig:scene_editing} shows several scene-editing applications enabled by map conditioning. Since the map is explicit, we can modify its components before rasterization and use the resulting map to control video generation.
At the agent level, this includes adding or removing vehicles (\Cref{fig:agent_control}) and adjusting their positions, headings, sizes, or speeds. At the road level, we can modify the layout, for example, by removing crosswalks  (\Cref{fig:road_control}). 
We can further control ego motion by modifying its trajectory to go straight (\Cref{fig:ego_straight}) or make a right turn (\Cref{fig:ego_turn}). As a result, the map undergoes corresponding rotations and transformations based on the ego actions, and the generated video reflects the specified maneuver.
Appearance can be controlled independently of scene layout through text prompts, which specify conditions such as weather and time of day. Additionally, to transfer the visual style to other datasets, we fine-tune the model on the target dataset, allowing us to generate videos with either nuScenes or Waymo visual characteristics from the same nuPlan map (\Cref{fig:appearance_control}).

\noindent\textbf{Image-to-Map Generation.}
Given a perspective video sequence, \method can generate the corresponding BEV map with road geometry and agent attributes. This allows the model to infer scene semantics from the input images, much like conventional 2D and 3D perception models. Examples of this emergent perception capability are shown in \Cref{fig:cond_generation}.
\section{Discussion}
\noindent\textbf{Limitations.}
Our method has two main limitations. First, it has difficulty capturing pedestrians. This is because pedestrians occupy only a few pixels, leaving limited spatial information for encoding and reconstruction. These inaccuracies can propagate to the generated video, resulting in artifacts. 
Second, our current map representation encodes road layouts and traffic agents in a single latent variable. This limits the flexibility to independently generate or manipulate different components of the map. For example, the model cannot support planning tasks in which agent trajectories are generated on a predefined road.

\noindent\textbf{Future Work.}
Future work includes extending JUMEAU to longer generation horizons to capture more complex and temporally consistent driving scenarios, as well as supporting multi-camera generation. An interesting direction is to exploit the metric-scale, occlusion-free map as a compact representation of the driving scene. Rather than maintaining the full visual history, the map could serve as a structured memory for long-horizon generation and support behavior rollouts over long periods.
\section{Conclusion}
We presented \method, a unified framework for jointly generating BEV maps and perspective driving videos. Rather than treating the map as a fixed conditioning signal, \method models maps and images as two interacting modalities in a joint generative process. 
A dedicated map VAE provides a compact representation of the scenes in BEV, while joint latent denoising improves generation quality and cross-modal alignment compared to state-of-the-art methods.
Furthermore, \method supports map-conditioned image generation for diverse fine-grained scene control. It also enables image-conditioned map generation, demonstrating the model's ability to recover structured scene information from visual observations.
These results offer a promising direction for building more controllable and versatile driving-world models.

\section*{LLM Usage Statement}
We used Claude and ChatGPT as assistive tools for writing, literature search, and code development. For writing, they helped edit and rephrase text, improve clarity, and suggest organizational changes in the abstract, introduction, related work, and discussion of results.
For literature search, they were used to identify potentially relevant prior work; however, the selection and verification of all cited references were performed by the authors. 
For code development, LLM-based tools assisted with identifying potential code errors, implementing data loaders and visualization utilities, and understanding code when adapting baseline methods. They were not used to design or conduct experiments, or to create figures and diagrams, which were produced by the authors.
All technical contributions, experimental designs, implementations, and results are the authors' own. The authors reviewed and verified all LLM-assisted text, code, and claims and take full responsibility for the content of the paper.
{
    \small
    \bibliographystyle{ieeenat_fullname}
    \bibliography{main}
}

\clearpage
\maketitlesupplementary
\appendix

\section{Implementation Details}

\subsection{Map VAE}
\noindent\textbf{Pre-processing.}
We crop a $64\,\mathrm{m}\times64\,\mathrm{m}$ map centered on the ego vehicle and rasterize it at $256\times256$ resolution, resulting in $0.25\,$m/pixel. All agent positions and headings are expressed in the ego frame, and attributes are normalized to [-1,1].

\noindent\textbf{Rasterization.}
A rasterization function $\mathcal{R}: M \rightarrow I_M$ maps a scene state to a $C_M=24$-channel image $I_M$. Road types are represented as binary masks in their respective channels. Agents are encoded as oriented bounding boxes, with pixels within each box populated by the corresponding agent attributes. Pixels not covered by any class are set to zero.

\noindent\textbf{Vectorization.}
We recover road types by thresholding the predicted masks, extracting their contours, and converting the resulting contours into polygons using OpenCV. These polygons are then transformed from image-pixel coordinates to world coordinates using a resolution of 0.25 m/pixel. We assume the road is in 2D with fixed height when performing this transformation.

We recover agents from the decoded rasters by thresholding the vehicle and pedestrian masks and clustering the resulting foreground pixels using DBSCAN~\cite{ester1996density}.
DBSCAN has two hyperparameters: the neighborhood radius $\epsilon$ and the minimum number of points required to form a cluster ($\text{minPts}$). We select these parameters based on the physical characteristics of the scene. Specifically, we set $\epsilon=1\,$m for vehicles and $\epsilon=0.5\,$m for pedestrians, reflecting the minimum expected distances between distinct agents. We determine $\text{minPts}$ based on the minimum pixel area of each class. To account for the reconstruction quality of our trained VAE, we evaluate a range of $L_2$ distance thresholds in $SE(2)$ and measure the resulting agent-level accuracy in \Cref{tab:instance_recover_threshold}.

\begin{table}
    \centering
    \resizebox{\linewidth}{!}{%
    \begin{tabular}{llcccccc}
    \toprule
        & Threshold (m) & 0.25 & 0.50 & 0.75 & 1.00 & 1.25 & 1.50\\
    \midrule
        \multirow{2}{*}{Vehicles} & Precision & 94.64 & 99.44 & 99.74 & 99.78 & 99.79 & 99.80\\
        & Recall & 94.38 & 99.17 & 99.46 & 99.50 & 99.51 & 99.52\\
    \midrule
        \multirow{2}{*}{Pedestrians} & Precision & 78.95 & 93.73 & 95.42 & 95.92 & 96.24 & 96.52\\
        & Recall & 66.62 & 79.09 & 80.51 & 80.94 & 81.21 & 81.44\\
    \bottomrule
    \end{tabular}}
    \caption{\textbf{Map VAE Reconstruction Results.} Precision and recall are computed by matching agents of the same class whose centers lie within the specified $SE(2)$ distance threshold.}
    \label{tab:instance_recover_threshold}
\end{table}

\noindent\textbf{Training.}
We train on nuPlan~\cite{karnchanachari2024towards} to ensure a fair comparison with SLEDGE. Unlike SLEDGE, which subsamples frames to maximize scene coverage, we use temporally contiguous clips and apply random $SE(2)$ translations and rotations for data augmentation. 

Following the multi-stage training strategy adopted by Wan~\cite{wan2025wan} and CogVideoX~\cite{yang2025cogvideox}, we first train the model on 5-frame videos and subsequently fine-tune it on varying video lengths. The spatial resolution is kept fixed at $256 \times 256$ throughout all training stages.
Because our map representation is appearance-free, it can be applied across datasets. For cross-dataset evaluation, we convert all datasets into a unified format using py123D~\cite{dauner2026123d} and evaluate the model on nuScenes~\cite{caesar2020nuscenes} and Waymo~\cite{sun2020scalability} without retraining or fine-tuning. Results are reported in \Cref{sec:reconstruction_supmat}.

\subsection{Diffusion Transformer}
\begin{figure}
\centering    
\begin{subfigure}{0.49\linewidth}
    \begin{tikzpicture}
    \node[anchor=south west,inner sep=0] (image) at (0,0) {\includegraphics[width=\linewidth]{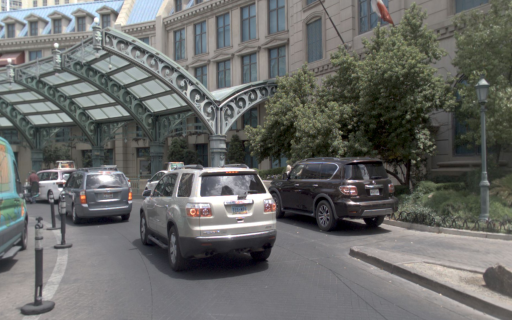}};
    \begin{scope}[x={(image.south east)},y={(image.north west)}]
        \draw[black,fill=green] (0.46,0.32) circle[radius=2pt];
    \end{scope}
    \end{tikzpicture}
    \caption*{Image query}
\end{subfigure}
\begin{subfigure}{0.49\linewidth}
    \centering
    \includegraphics[width=0.62\linewidth]{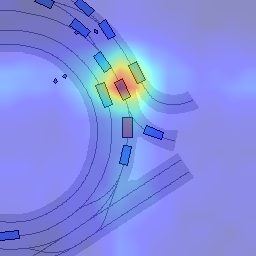}
    \caption*{Corresponding attention on map}
\end{subfigure}
\begin{subfigure}{0.49\linewidth}
    \centering
    \begin{tikzpicture}
    \node[anchor=south west,inner sep=0] (image) at (0,0) {\includegraphics[width=.62\linewidth]{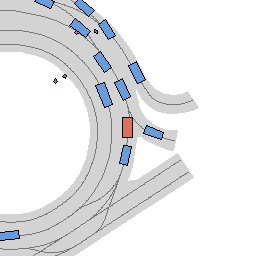}};
    \begin{scope}[x={(image.south east)},y={(image.north west)}]
        \draw[black,fill=green] (0.49,0.62) circle[radius=2pt];
    \end{scope}
    \end{tikzpicture}
    \caption*{Map query}
\end{subfigure}
\begin{subfigure}{0.49\linewidth}
    \includegraphics[width=\linewidth]{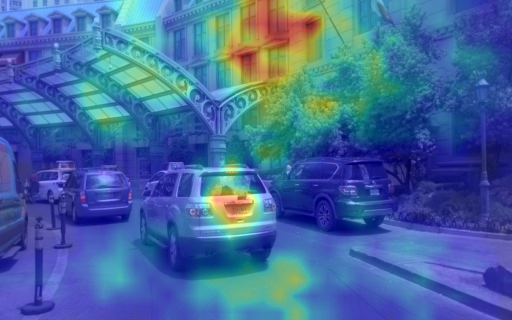}
    \caption*{Corresponding attention on image}
\end{subfigure}
\caption{\textbf{Multi-Modal Attention Visualization.} Given a \textbf{\textcolor{green}{query point}} in either the perspective image or the BEV map, we compute the query-key attention weights from the multi-modal attention layer at a denoising timestep of $t=0.5$ and visualize the attention maps.
}
\label{fig:attention_vis}
\end{figure}

To further investigate the cross-modal interactions learned by \method, we visualize the attention maps between perspective images and BEV maps, as shown in \Cref{fig:attention_vis}.

\subsection{Baseline Implementations}
\emph{SLEDGE~\cite{chitta2024sledge}.}
We use the official implementation and follow its prescribed preprocessing and training pipeline. We find that the default RVAE training configuration results in underfitting, so we extend training to 100 epochs. This improves its performance, with our implementation achieving higher precision and recall than those reported in the original paper. Despite this adjustment, \method still outperforms the SLEDGE across both reconstruction and generation.

\emph{UMGen~\cite{wu2025generating}.} 
We use the official checkpoint and adapt the inference pipeline for evaluation. We first generate an initial scene with the TAR module disabled, then use this scene as a starting frame and enable TAR to generate the subsequent sequence. To ensure a comparable spatial extent, we crop the map to a $64\,\mathrm{m}\times64\,\mathrm{m}$ region.

Note that different approaches employ different class definitions and rasterization functions. To ensure a fair comparison, we follow each baseline's respective dataloader and preprocessing pipeline when reproducing its results. This minimizes the impact of differences in representation and implementation choices during evaluation, ensuring that each method is assessed under its intended input conventions.

For methods based on cascaded generation pipelines, the available implementations and evaluations do not provide a sufficiently complete end-to-end setup to reproduce and assess their joint generation capabilities. 
Specifically, we examined the public repositories of X-Scene\footnote{https://github.com/yuyang-cloud/X-Scene}~\cite{yang2026x} and DriveDreamer-2\footnote{https://github.com/f1yfisher/DriveDreamer2}~\cite{zhao2025drivedreamer}, two methods that propose text-driven scene generation through a cascaded pipeline (text → layout → scene). X-Scene's released code covers occupancy and video generation conditioned on BEV layouts or occupancy, but contains no script or documentation for the high-level text-to-layout stage described in the paper. DriveDreamer-2 releases only the multi-view video-generation inference stage, which consumes pre-extracted 3D boxes and HDMaps from nuScenes. The LLM interface that converts user queries into agent trajectories and the subsequent HDMap generator are not provided, and its text prompts are limited to fixed weather descriptions.
We therefore do not include them.

\subsection{Off-the-shelf Models for Alignment Evaluation}
\label{sec:supp_pseudo_gt}

To measure cross-modal alignment, MonoCoP~\cite{zhang2026unleashing} and BEVFusion~\cite{liu2023bevfusion} are used as off-the-shelf models to predict pseudo ground-truth labels from generated images. Below, we detail how both models are adapted to nuPlan and report their accuracy on real nuPlan annotations.

MonoCoP is a SoTA monocular 3D object detector whose released weights are trained on the KITTI 3D object detection benchmark and evaluated using the KITTI protocol. To adapt it to nuPlan, we update the data pipeline and train the model from scratch on the nuPlan training split for 250 epochs. We also adapt the evaluation protocol to follow the nuScenes~\cite{caesar2020nuscenes} convention.

For BEV map segmentation, we initialize BEVFusion from the pretrained camera-only checkpoint and fine-tune it on the nuPlan training split under front-camera setting for 40 epochs. We disable class-balanced grouping and sampling because our evaluation focuses on the dominant map classes: drivable areas and pedestrian crossings.

\begin{table}[t]
    \centering
    \footnotesize
    \setlength{\tabcolsep}{4pt}
    \begin{tabular}{ccccc}
        \toprule
        \multicolumn{3}{c}{Vehicle (MonoCoP~\cite{zhang2026unleashing})} & \multicolumn{2}{c}{Map (BEVFusion~\cite{liu2023bevfusion})} \\
        \cmidrule(lr){1-3} \cmidrule(lr){4-5}
        mAP$\uparrow$ & BEV IoU$\uparrow$ & 2D IoU$\uparrow$ & Road IoU$\uparrow$ & Crosswalk IoU$\uparrow$ \\
        \midrule
        72.98 & 67.19 & 76.72 & 95.65 & 63.82 \\
        \bottomrule
    \end{tabular}
    \caption{Accuracy of the off-the-shelf models on the nuPlan validation set.}
    \label{tab:off_the_shelf_model}
\end{table}

\Cref{tab:off_the_shelf_model} reports the accuracy of both models on nuPlan validation split. Consistent with the main paper, all metrics are computed within the camera field of view and up to 32\,m from the ego vehicle. They serve as a practical upper bound for the cross-modal alignment scores.

\section{Additional Results}

\subsection{Map VAE Reconstruction}
\label{sec:reconstruction_supmat}
We report additional nuPlan-trained map VAE reconstruction metrics on Waymo and nuScenes in \Cref{tab:map_reconstruction_supmat}.
It demonstrates that our map VAE generalizes effectively beyond nuPlan without sacrificing reconstruction quality.

\begin{table}[t]
    \centering
    \begin{subtable}{0.85\linewidth}
        \centering
        \resizebox{\linewidth}{!}{%
        \begin{tabular}{lccccccc}
        \toprule
            \multirow{2}{*}{Method} & \multicolumn{5}{c}{Segmentation$\uparrow$} & \multicolumn{2}{c}{Regression$\downarrow$}\\
            \cmidrule(lr){2-6}
            \cmidrule(lr){7-8}
            & R & X & V & P & mIoU & V & P\\
        \midrule
            SLEDGE~\cite{chitta2024sledge} & 84.07 & - & 49.03 & 29.49 & 54.19 & 1.5204 & 0.8038\\
            Our map VAE & \textbf{98.71} & \textbf{91.87} & \textbf{88.66} & \textbf{60.41} & \textbf{84.91} & \textbf{0.1598} & \textbf{0.2954}\\
        \bottomrule
        \end{tabular}}
        \caption{Waymo}
        \label{tab:waymo_results}
    \end{subtable}
    \hfill
    \begin{subtable}{\linewidth}
        \centering
        \resizebox{\linewidth}{!}{%
        \begin{tabular}{lcccccccc}
        \toprule
            \multirow{2}{*}{Method} & \multicolumn{6}{c}{Segmentation$\uparrow$} & \multicolumn{2}{c}{Regression$\downarrow$}\\
            \cmidrule(lr){2-7}
            \cmidrule(lr){8-9}
            & R & X & S & V & P & mIoU & V & P\\
        \midrule
            SLEDGE~\cite{chitta2024sledge} & 84.86 & - & - & 45.15 & 31.10 & 53.70 & 1.9750 & 0.6573\\
            Our map VAE & \textbf{97.79} & \textbf{89.15} & \textbf{95.28} & \textbf{85.90} & \textbf{59.40} & \textbf{85.50} & \textbf{0.1611} & \textbf{0.1833}\\
        \bottomrule
        \end{tabular}}
        \caption{nuScenes}
        \label{tab:nuscenes_results}
    \end{subtable}

    \caption{\textbf{Generalization of the map VAE.} Map reconstruction results on the Waymo and nuScenes validation sets. All models are trained on nuPlan only and evaluated without fine-tuning.}
    \label{tab:map_reconstruction_supmat}
\end{table}

\subsection{Map VAE ablation}

\begin{table}
    \centering
    \resizebox{0.75\linewidth}{!}{%
    \begin{tabular}{lccc}
    \toprule
        Method & Position & Heading & Extent\\
    \midrule
        From attribute (Rasterizing) & \textbf{1.57} & \textbf{0.01} & \textbf{0.44}\\
        From mask (Box-fitting) \ & 72.90 & 1.73 & 54.86\\
    \bottomrule
    \end{tabular}}
    \caption{\textbf{Recovering agent attributes.} We report MSE ($\times10^{-2}$, lower is better) between recovered and ground-truth agent attributes on nuPlan validation set. \emph{Box-fitting} fits oriented rectangles to the mask; \emph{Rasterizing attributes} (ours) reads the attributes stored in the decoded pixels.}
    \label{tab:map_vae_ablation}
\end{table}

We ablate the agent attribute channels from our representation, leaving only a binary mask per class in the rasterized image. A natural alternative to obtain agent properties is to recover them geometrically from the decoded masks. We implement this approach as a baseline: we first separate instances by grouping connected pixels, then fit an oriented bounding box to each instance mask using least squares. The center, heading, and extent are then extracted from the fitted box.
We report the recovered boxes MSE on $SE(2)$ box attributes, and compare against our approach, which reads the attributes stored in the decoded pixels. 
As shown in \Cref{tab:map_vae_ablation}, box fitting yields substantially higher errors in position, heading, and extent, with differences of several orders of magnitude. 
This reflects the sensitivity of least-squares fitting to noise and motivates our explicit attribute prediction in the map VAE. Binary masks are inherently ambiguous: they do not preserve the orientation of the underlying rectangle and are limited by the spatial resolution of the raster grid. Moreover, our representation encodes richer 3D and dynamic attributes, such as height, elevation, and velocity, that cannot be recovered from 2D binary masks alone.

\subsection{Conditional Generation}
We evaluate \method in both directions of the conditional setting, with results on the nuScenes validation set reported in \Cref{tab:condition_generation}.
For map-to-image generation, we compare against DriveDreamer~\cite{wang2024drivedreamer} and WoVoGen~\cite{lu2024wovogen} using FID and FVD.
\method achieves the best scores on both metrics. The gain is larger on FVD, which is reduced by roughly 42\% relative to WoVoGen, indicating better temporal consistency in the generated videos.
For image-to-map generation, we evaluate against BEVFusion~\cite{liu2023bevfusion}, using its released camera-only baseline trained on nuScenes for 3D object detection and map segmentation. For vehicles, we report the F1 score at a $2.0\,\text{m}$ center-distance threshold, while all other metrics follow the conventions of the main paper. Although trained purely as a generative model, \method outperforms BEVFusion in both road IoU and crosswalk IoU, while remaining competitive on 3D bounding-box detection.

\begin{figure}

\centering
\setlength{\tabcolsep}{0.002\linewidth}
\begin{tabular}{ccc}
    \includegraphics[width=0.20\linewidth]{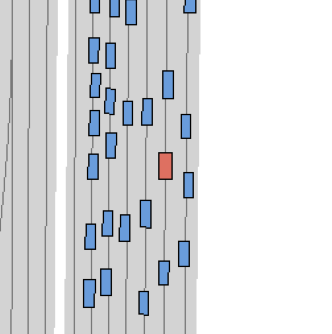} & \includegraphics[width=0.32\linewidth]{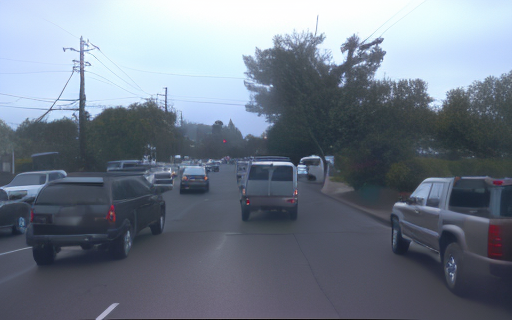} & 
    \includegraphics[width=0.32\linewidth]{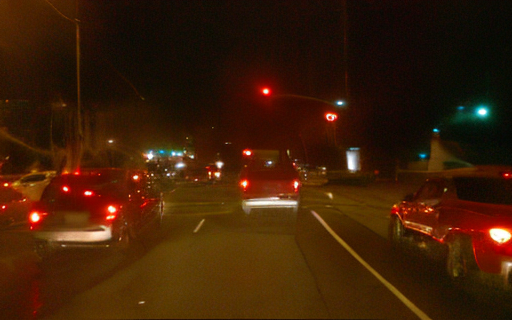}\\
    \includegraphics[width=0.20\linewidth]{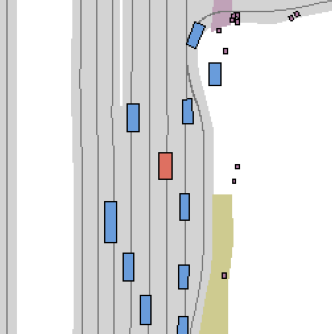} & \includegraphics[width=0.32\linewidth]{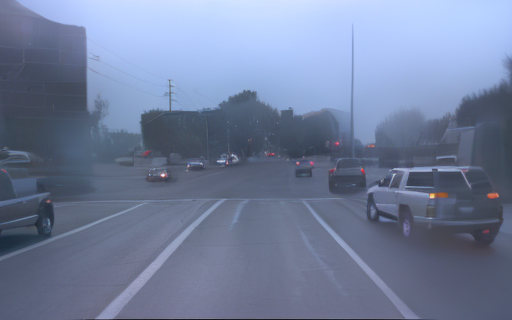} & 
    \includegraphics[width=0.32\linewidth]{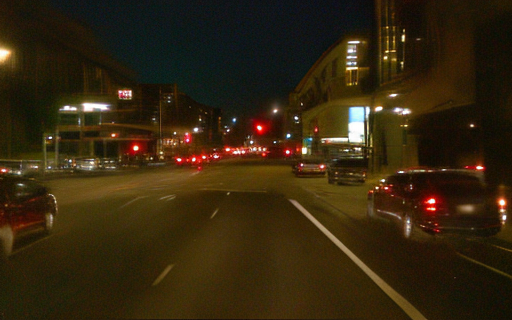}\\
    Map Input & Daytime & Nighttime\\
\end{tabular}
\caption{\textbf{Additional controlled generation.} \method supports prompt conditioning for changing scene appearance.}
\label{fig:text_control}
\end{figure}

We illustrate the text controllability of \method in \Cref{fig:text_control}. We extract scene descriptions from the Waymo dataset's metadata and curate them into text prompts. The prompts are tokenized and encoded with Wan's T5 encoder, and the resulting embeddings are injected into the DiT via cross-attention.

\subsection{Joint-Generation}
\begin{figure*}
\def\fgsize{0.18}    %
\def\imgsize{0.3}   %
\def\tcolw{0.03}     %

\centering
\setlength{\tabcolsep}{0.002\linewidth}
\renewcommand{\arraystretch}{1.5}
\newcolumntype{T}{>{\centering\arraybackslash}m{\tcolw\textwidth}}
\newcolumntype{M}{>{\centering\arraybackslash}m{\fgsize\textwidth}}
\newcolumntype{I}{>{\centering\arraybackslash}m{\imgsize\textwidth}}

\begin{tabular}{TMIMI}
    \rotatebox{90}{$t=0\,\mathrm{s}$} &
    \includegraphics[width=\fgsize\textwidth]{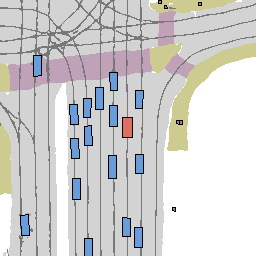} &
    \includegraphics[width=\imgsize\textwidth]{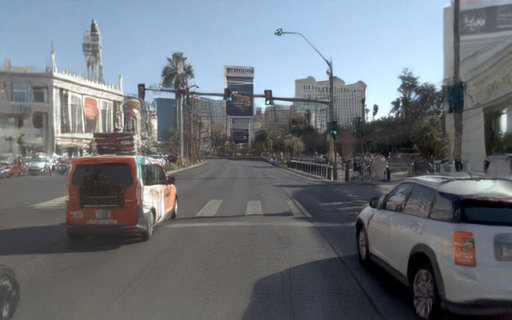} &
    \includegraphics[width=\fgsize\textwidth]{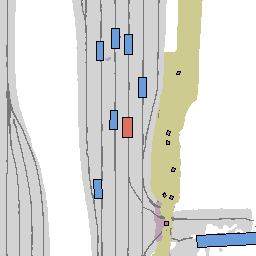} &
    \includegraphics[width=\imgsize\textwidth]{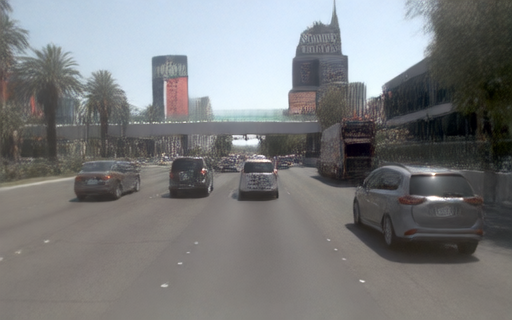}\\

    \rotatebox{90}{$t=2\,\mathrm{s}$} &
    \includegraphics[width=\fgsize\textwidth]{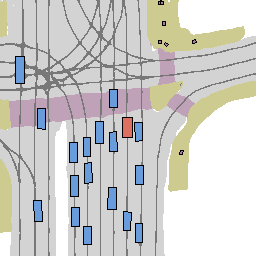} &
    \includegraphics[width=\imgsize\textwidth]{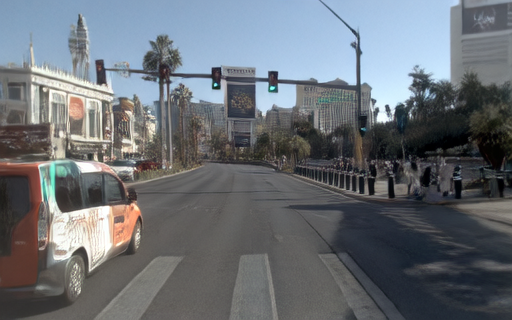} &
    \includegraphics[width=\fgsize\textwidth]{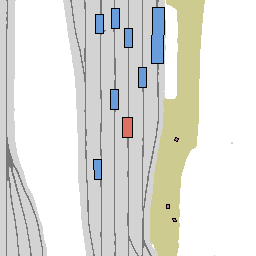} &
    \includegraphics[width=\imgsize\textwidth]{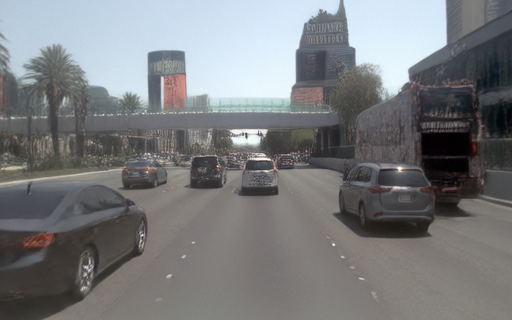}\\

    \rotatebox{90}{$t=4\,\mathrm{s}$} &
    \includegraphics[width=\fgsize\textwidth]{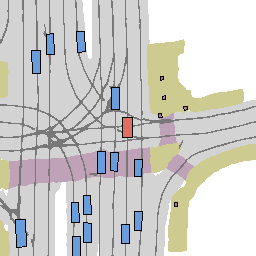} &
    \includegraphics[width=\imgsize\textwidth]{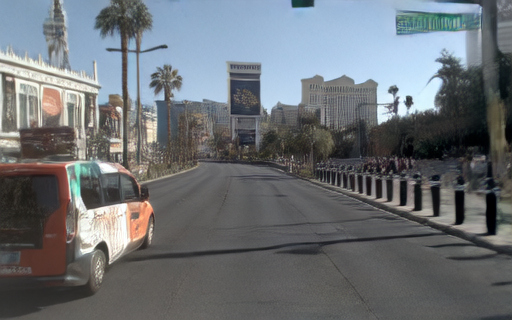} &
    \includegraphics[width=\fgsize\textwidth]{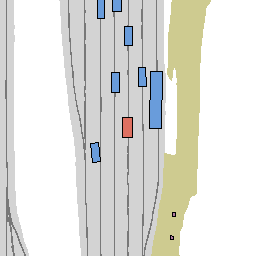} &
    \includegraphics[width=\imgsize\textwidth]{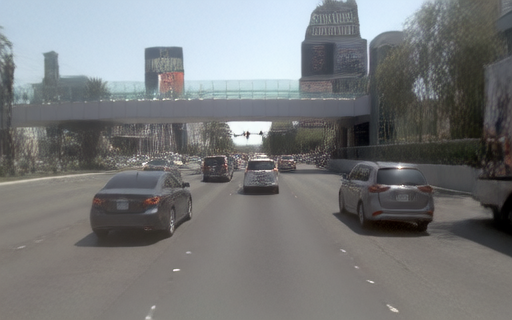}\\

    \rotatebox{90}{$t=6\,\mathrm{s}$} &
    \includegraphics[width=\fgsize\textwidth]{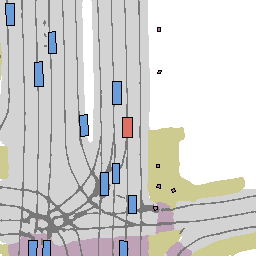} &
    \includegraphics[width=\imgsize\textwidth]{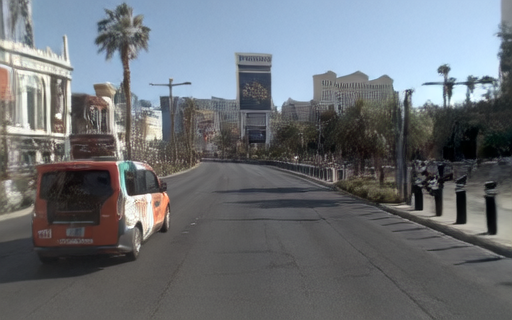} &
    \includegraphics[width=\fgsize\textwidth]{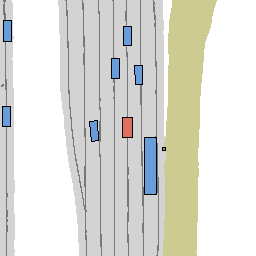} &
    \includegraphics[width=\imgsize\textwidth]{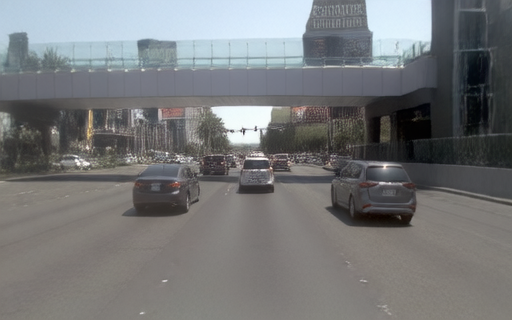}\\

    \rotatebox{90}{$t=8\,\mathrm{s}$} &
    \includegraphics[width=\fgsize\textwidth]{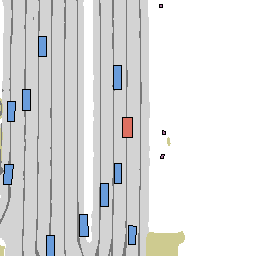} &
    \includegraphics[width=\imgsize\textwidth]{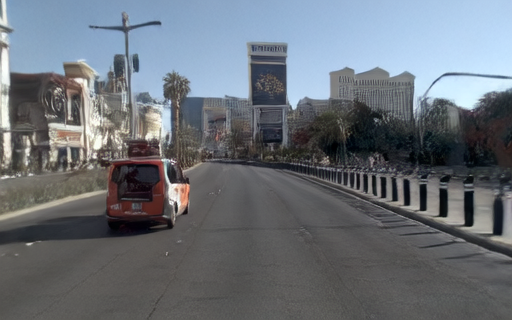} &
    \includegraphics[width=\fgsize\textwidth]{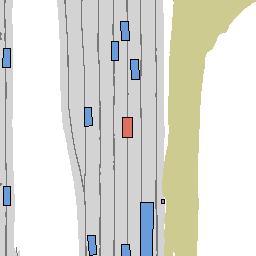} &
    \includegraphics[width=\imgsize\textwidth]{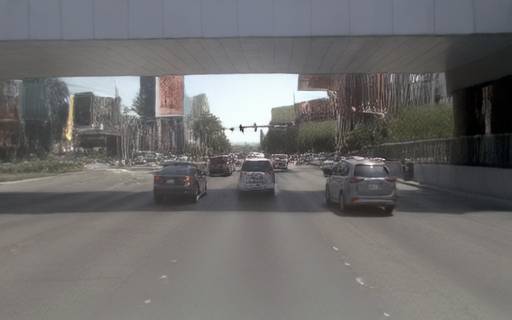}\\
\end{tabular}
\caption{Additional results of multi-modal driving scenes on nuPlan.}
\label{fig:joint_generation_supmat1}
\end{figure*}

\begin{figure*}
\def\fgsize{0.18}    %
\def\imgsize{0.3}   %
\def\tcolw{0.03}     %

\centering
\setlength{\tabcolsep}{0.002\linewidth}
\renewcommand{\arraystretch}{1.5}
\newcolumntype{T}{>{\centering\arraybackslash}m{\tcolw\textwidth}}
\newcolumntype{M}{>{\centering\arraybackslash}m{\fgsize\textwidth}}
\newcolumntype{I}{>{\centering\arraybackslash}m{\imgsize\textwidth}}

\begin{tabular}{TMIMI}
    \rotatebox{90}{$t=0\,\mathrm{s}$} &
    \includegraphics[width=\fgsize\textwidth]{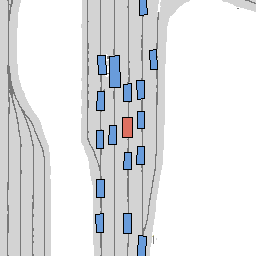} &
    \includegraphics[width=\imgsize\textwidth]{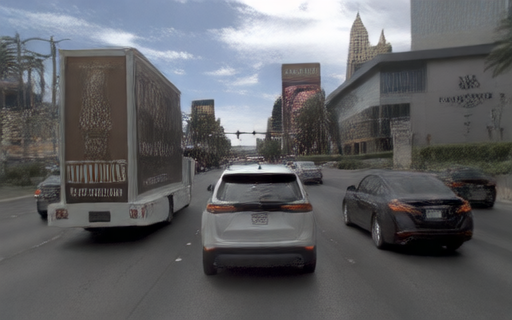} &
    \includegraphics[width=\fgsize\textwidth]{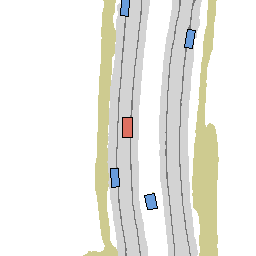} &
    \includegraphics[width=\imgsize\textwidth]{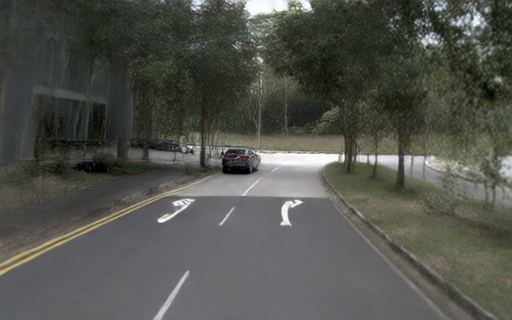}\\

    \rotatebox{90}{$t=2\,\mathrm{s}$} &
    \includegraphics[width=\fgsize\textwidth]{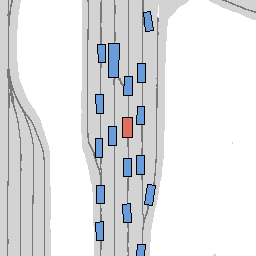} &
    \includegraphics[width=\imgsize\textwidth]{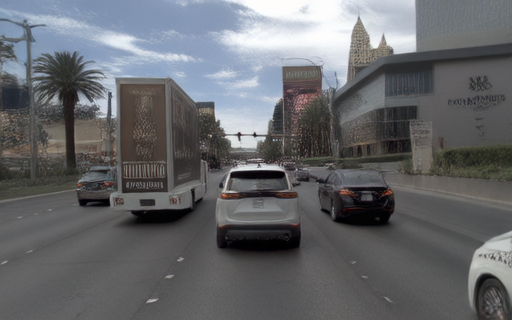} &
    \includegraphics[width=\fgsize\textwidth]{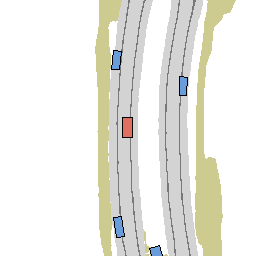} &
    \includegraphics[width=\imgsize\textwidth]{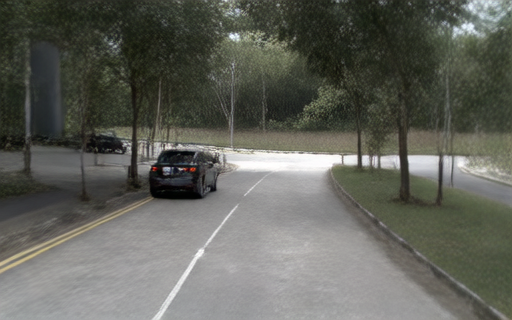}\\

    \rotatebox{90}{$t=4\,\mathrm{s}$} &
    \includegraphics[width=\fgsize\textwidth]{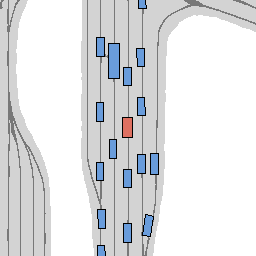} &
    \includegraphics[width=\imgsize\textwidth]{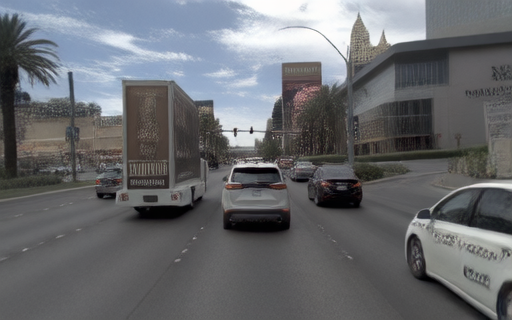} &
    \includegraphics[width=\fgsize\textwidth]{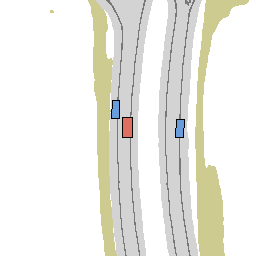} &
    \includegraphics[width=\imgsize\textwidth]{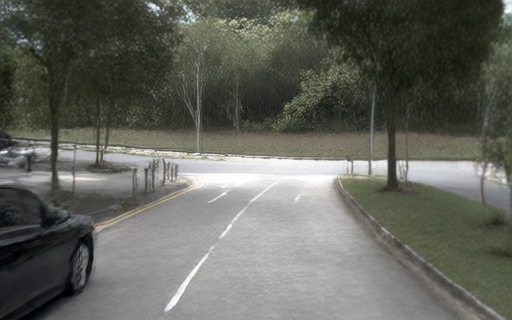}\\

    \rotatebox{90}{$t=6\,\mathrm{s}$} &
    \includegraphics[width=\fgsize\textwidth]{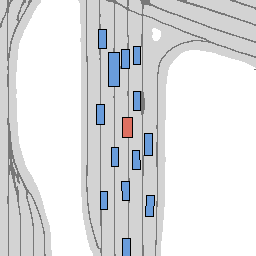} &
    \includegraphics[width=\imgsize\textwidth]{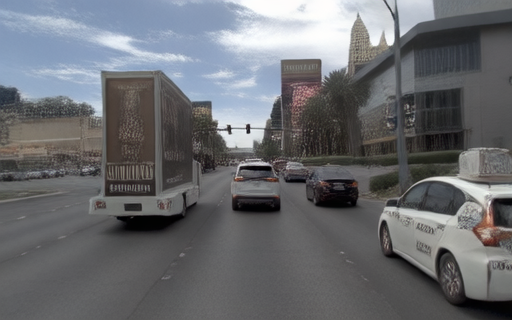} &
    \includegraphics[width=\fgsize\textwidth]{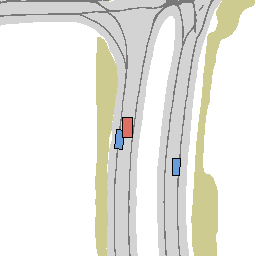} &
    \includegraphics[width=\imgsize\textwidth]{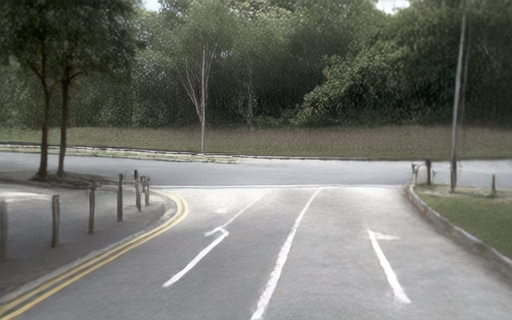}\\

    \rotatebox{90}{$t=8\,\mathrm{s}$} &
    \includegraphics[width=\fgsize\textwidth]{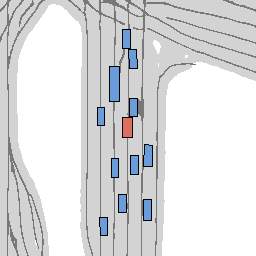} &
    \includegraphics[width=\imgsize\textwidth]{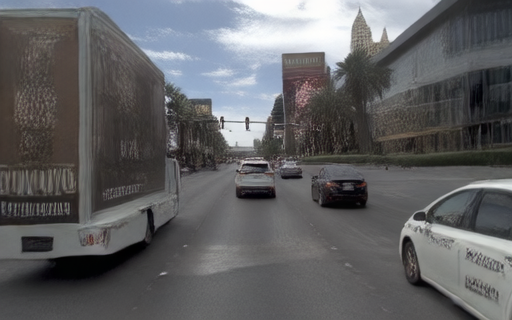} &
    \includegraphics[width=\fgsize\textwidth]{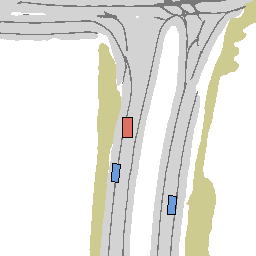} &
    \includegraphics[width=\imgsize\textwidth]{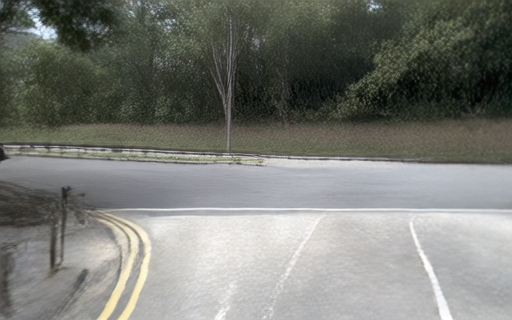}\\
\end{tabular}
\caption{Additional results of multi-modal driving scenes on nuPlan.}
\label{fig:joint_generation_supmat2}
\end{figure*}

We provide additional qualitative results in \Cref{fig:joint_generation_supmat1} and \Cref{fig:joint_generation_supmat2}.

\begin{table}
    \centering
    \resizebox{\linewidth}{!}{%
    \begin{tabular}{lccccccc}
    \toprule
        \multirow{3}{*}{Method} & \multicolumn{2}{c}{Map to Image $\downarrow$}  & \multicolumn{4}{c}{Image to Map $\uparrow$} \\
        \cmidrule(lr){2-3}
        \cmidrule(lr){4-7}
         & Image & Image & Vehicle & Vehicle & Road & Crosswalk\\
         & FID & FVD & F1 & BEV IoU & IoU & IoU\\
    \midrule
        DriveDreamer~\cite{wang2024drivedreamer} & 52.60 & 452.00 & - & - & - & -\\
        WoVoGen~\cite{lu2024wovogen} & 27.60 & 417.70 & - & - & -\\
        BEVFusion~\cite{liu2023bevfusion} & - & - & 54.06 & \textbf{54.67} & 85.73 & 44.35 \\
        Ours & \textbf{26.62} & \textbf{242.91} & \textbf{73.94}  & 43.70  & \textbf{86.78} & \textbf{53.83} \\
    \bottomrule
    \end{tabular}}
    \caption{Conditional generation results on nuScenes validation.}
    \label{tab:condition_generation}
\end{table}

\newpage

\end{document}